\documentclass[10pt,twocolumn,letterpaper]{article}

\usepackage[pagenumbers]{cvpr}
\usepackage{cuted}        
\usepackage{currfile}
\usepackage{multirow}
\usepackage{pifont}

\usepackage{tikz}
\usetikzlibrary{arrows.meta,positioning,calc,fit,backgrounds}
\usepackage{array}
\usepackage{longtable}
\usepackage{microtype}
\usepackage{needspace}    
\usepackage{algorithm}
\usepackage{algorithmic}

\definecolor{cvprblue}{rgb}{0.21,0.49,0.74}
\usepackage[pagebackref,breaklinks,colorlinks,allcolors=cvprblue]{hyperref}
\hypersetup{
    pdftitle={Relate2Act: A Relationship-Conditioned Policy for Long-Horizon Manipulation},
    pdfauthor={Daniel Ekpo, Pranav Puranik, Prateksha Udhayanan, Anubhav Gupta, Pulkit Kumar, Abhinav Shrivastava}
}

\title{Relate2Act: A Relationship-Conditioned Policy\\for Long-Horizon Manipulation}
\author{Daniel Ekpo\quad Pranav Puranik\quad Prateksha Udhayanan\\
Anubhav Gupta\quad Pulkit Kumar\quad Abhinav Shrivastava\\[4pt]
University of Maryland, College Park}

\makeatletter
\g@addto@macro\@maketitle{
\noindent\begin{minipage}{\textwidth}
    \makebox[\linewidth][c]{\includegraphics[width=0.97\linewidth]{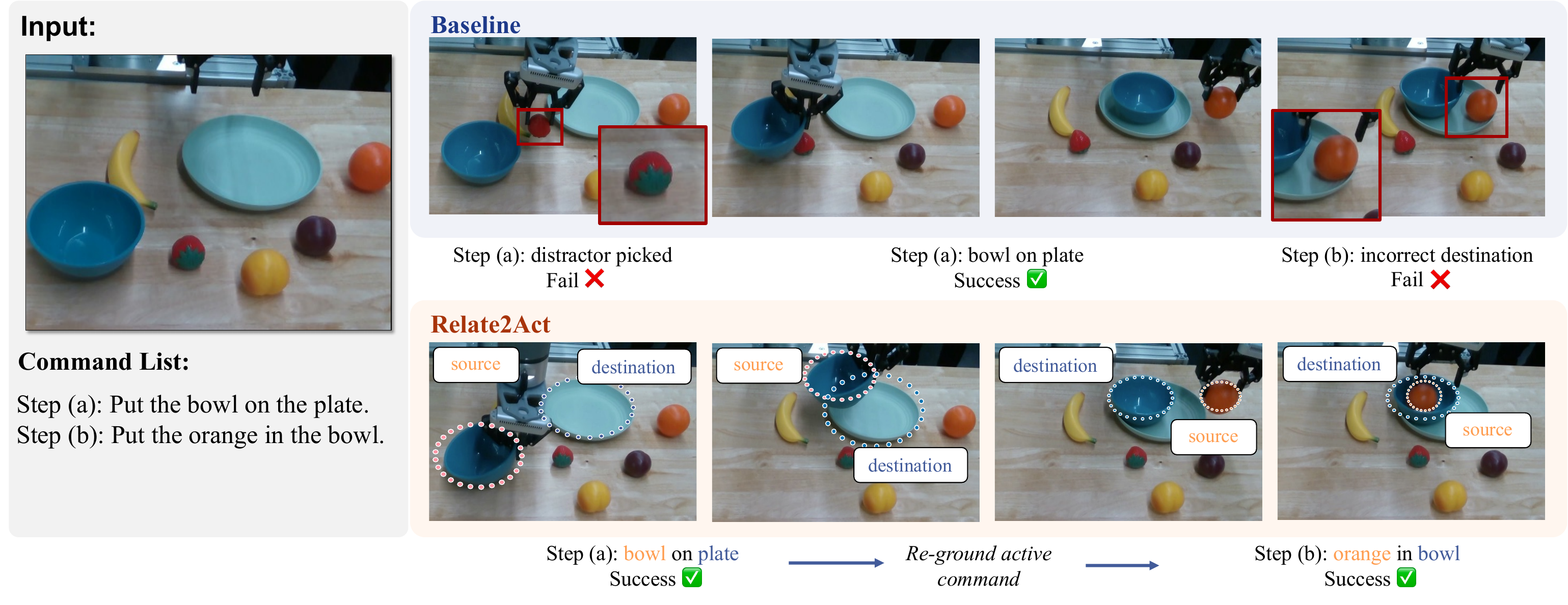}}
    \captionsetup{hypcap=false}
    \captionof{figure}{\textbf{Relate2Act improves generalization.} The scene includes objects not seen in demonstrations for this task. The baseline incorrectly picks up an irrelevant object. Even after correctly placing the bowl in a later stage, it fails to identify the bowl as the destination for the orange. Relate2Act explicitly grounds the source and destination at each stage, updating the bowl's role from source to destination and completing the task.}
    \label{fig:teaser}
\end{minipage}\par\smallskip
}
\makeatother

\begin{document}
\maketitle
\setlength{\textfloatsep}{12pt plus 2pt minus 2pt}
\setlength{\dbltextfloatsep}{12pt plus 2pt minus 2pt}
\setlength{\floatsep}{10pt plus 2pt minus 2pt}
\setlength{\intextsep}{10pt plus 2pt minus 2pt}
\captionsetup{skip=5pt}
\setlength{\abovedisplayskip}{11pt plus 2pt minus 2pt}
\setlength{\belowdisplayskip}{11pt plus 2pt minus 2pt}
\setlength{\abovedisplayshortskip}{7pt plus 2pt minus 2pt}
\setlength{\belowdisplayshortskip}{7pt plus 2pt minus 2pt}
\begin{figure*}[t]
    \centering
    \includegraphics[width=\textwidth]{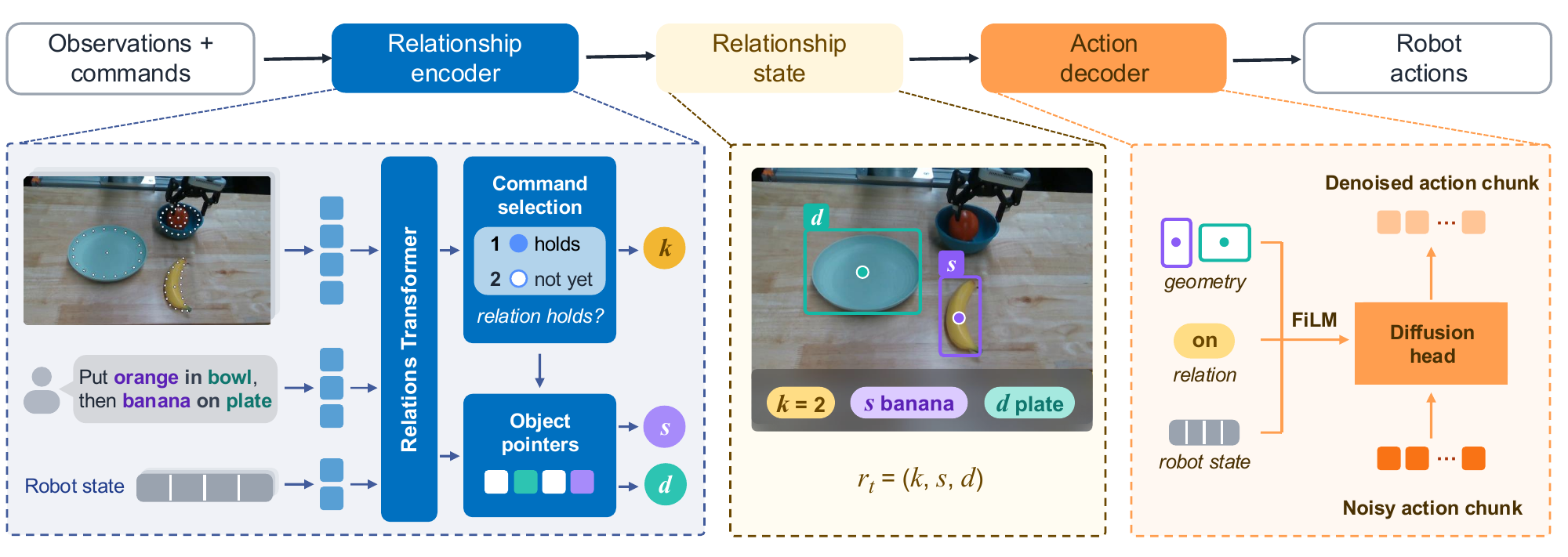}
    \caption{\textbf{Relate2Act overview.} The relationship encoder takes object-point and robot-state histories and an ordered command list as input and predicts the active command index $k_t$ and its source and destination object indices $s_t,d_t$. Each input is processed by an encoder and then jointly processed by a transformer. Specific heads predict the task stage and source and destination object pointers. An action head conditioned on the predicted objects' geometry predicts robot actions.}
    \label{fig:approach}
\end{figure*}

\begin{table*}[t]
    \centering
    \caption{\textbf{Manipulation success across benchmarks.} Simulation entries average full-task success (\%) across training seeds. Real-world entries give the percentage of 100 trials completed by each method. Trk and Sim denote tracked and simulator points. Best results per column are bold and second-best results are underlined, including ties. A dash marks an unavailable result. The supplement reports success by task length and sample standard deviations across training seeds. $\dagger$ 3D Diffuser Actor retains its native RGB-D frontend from the same camera in real-world evaluation, preserving the pretrained CLIP visual features that a points-only adaptation would remove; its simulation results use the shared object-point inputs.}
    \label{tab:main}
    \small
    \setlength{\tabcolsep}{4pt}
    \renewcommand{\arraystretch}{1.12}
    \begin{tabular*}{\textwidth}{@{\extracolsep{\fill}}lrrrrrrrrr@{}}
\toprule
\multirow{2}{*}{Method} & \multicolumn{2}{c}{\shortstack{RoboCasa-Relations\\Trained tasks}} & \multicolumn{2}{c}{LIBERO-Spatial} & \multicolumn{2}{c}{LIBERO-10} & \multicolumn{2}{c}{RoboCasa-Atomic} & \shortstack{Real\\world} \\
\cmidrule(lr){2-3}\cmidrule(lr){4-5}\cmidrule(lr){6-7}\cmidrule(lr){8-9}
 & Trk & Sim & Trk & Sim & Trk & Sim & Trk & Sim & All tasks \\
\midrule
ACT & 5.1 & 10.7 & 80.7 & 95.6 & 58.2 & 64.4 & 27.9 & 28.8 & 20.0 \\
BAKU & 10.9 & 13.5 & 73.3 & 76.5 & 37.5 & 49.2 & 32.9 & 31.6 & --- \\
DP & 26.5 & 28.9 & 81.1 & 83.7 & 53.5 & 62.9 & 35.3 & 35.5 & 18.0 \\
DP3 & 10.3 & 16.7 & \underline{88.3} & \underline{96.4} & \underline{68.2} & \underline{77.4} & \underline{42.6} & 43.2 & 14.0 \\
MT-ACT & 43.2 & \underline{54.7} & 83.2 & 87.6 & 54.1 & 56.6 & 34.3 & 37.5 & 38.0 \\
3D Diffuser Actor & \underline{46.0} & 42.0 & 53.4 & 62.0 & 33.1 & 41.0 & 39.8 & \underline{48.4} & \underline{70.0}$^{\dagger}$ \\
\textbf{Relate2Act} & \textbf{78.9} & \textbf{88.2} & \textbf{92.9} & \textbf{96.8} & \textbf{85.1} & \textbf{90.5} & \textbf{49.2} & \textbf{56.6} & \textbf{81.0} \\
\bottomrule
    \end{tabular*}
\end{table*}

\begin{figure*}[t]
    \centering
    \includegraphics[width=\textwidth]{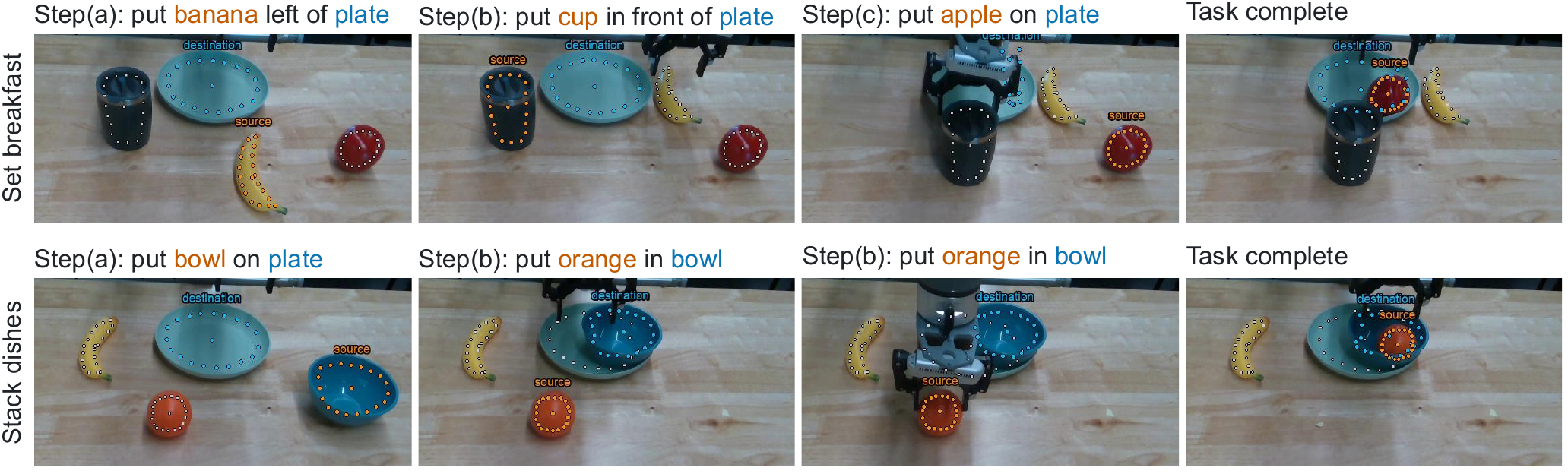}
    \caption{\textbf{Grounding object roles across task stages.} Top: a task with three subtasks places the \textcolor[HTML]{FF9100}{banana} left of the \textcolor[HTML]{2878DD}{plate}, the \textcolor[HTML]{FF9100}{cup} in front of the \textcolor[HTML]{2878DD}{plate}, and the \textcolor[HTML]{FF9100}{apple} on the \textcolor[HTML]{2878DD}{plate}. Relate2Act correctly selects the plate as the destination throughout, while the source object and its relation to the plate change across subtasks. Bottom: a task with two subtasks places the \textcolor[HTML]{FF9100}{bowl} on the \textcolor[HTML]{2878DD}{plate}, then the \textcolor[HTML]{FF9100}{orange} in the \textcolor[HTML]{2878DD}{bowl}. Relate2Act selects the bowl as the source in the first subtask and as the destination in the second, updating its role as execution progresses. Orange and blue points mark the selected source and destination.}
    \label{fig:qualitative_real}
\end{figure*}

\begin{abstract}
Imitation learning has enabled robot policies to perform diverse manipulation tasks from expert demonstrations. However, long-horizon tasks remain challenging because the policy must track task progress and reground the relevant objects as their roles change across stages. We introduce Relate2Act, a relationship-conditioned policy that explicitly predicts the active command and its source and destination objects. A relationship encoder estimates whether commanded relations hold and uses these estimates to track task progress and update object grounding during execution. The selected objects’ geometry and requested relation then condition a diffusion action decoder. This enables sequential execution and generalization to novel combinations of familiar objects and relations. We introduce RoboCasa-Relations to evaluate these capabilities. Relate2Act achieves 78.9\% full-task success vs.\ 46.0\% for 3D Diffuser Actor (3DDA). With simulator points, novel-combination success reaches 47.4\% vs.\ 12.1\% for 3DDA. On real-world tasks, Relate2Act achieves 81.0\% success vs.\ 70.0\% for 3DDA. See the project page at \url{https://relate2act.github.io/}.
\end{abstract}

\section{Introduction}
\label{sec:intro}
Imitation learning has enabled robot policies to acquire manipulation skills from expert demonstrations~\cite{zhao2023act,chi2023diffusion,huang2025trend}. However, multi-step tasks remain challenging. As objects move across task steps, the policy must track which objects to manipulate and their potential destinations. As the task progresses, an object that serves as the source in one step may become the destination in the next. Hence, a policy must track task progress and reground itself as object roles change.

Direct imitation policies learn these decisions implicitly from expert demonstrations. Object-centric methods such as VIOLA~\cite{zhu2022viola} and GROOT~\cite{zhu2023groot} improve control by representing task-relevant objects, but still leave object role inference implicit. We argue that explicit source and destination object assignments provide important grounding to enable robot policies to focus on the current task step and relevant objects. To this end, we introduce \textbf{Relate2Act}, a relationship-conditioned policy that represents each task stage through its source object, destination object, and desired relation. The geometry of these objects then conditions action generation.

Since an object can be the source in one command and the destination in another, its role depends on the active command. Relate2Act uses a relationship encoder to predict the active command and its source and destination objects from an ordered command list, object-point trajectories, and robot state. The encoder estimates whether each commanded relation holds and uses these estimates to track task progress, updating its predictions as the robot executes the task.

A shared diffusion decoder generates actions conditioned on the selected objects’ geometry, robot state, and the requested relation. This conditioning supports generalization to novel object--relation combinations absent from the demonstrations. The same \texttt{execute(source, relation, destination)} interface also allows a high-level language-model planner to specify commands for the learned decoder.

We introduce \textbf{RoboCasa-Relations}, a benchmark built on RoboCasa~\cite{robocasa2024}, to evaluate long-horizon manipulation and generalization to novel object–relation combinations. Its 55 base tasks contain one to four subtasks over six spatial relations, with shared objects and tasks that manipulate the same object more than once. We evaluate held-out source–relation–destination combinations, where the objects and relations are individually seen during training. We additionally evaluate articulated manipulation in RoboCasa-Atomic, LIBERO, and ten real-world manipulation tasks.

On RoboCasa-Relations, Relate2Act achieves 78.9\% full-task success, compared with 46.0\% for 3D Diffuser Actor (3DDA)~\cite{pmlr-v270-ke25a}. On novel object--relation combinations with simulator points, it achieves 47.4\% vs. 12.1\% for 3DDA. On real-world tasks with three subtasks, it achieves 63.3\% success vs. 23.3\% for 3DDA. When additional objects change the scene beyond the task's demonstrations, Relate2Act achieves 90\% success vs. 30\% for 3D Diffuser Actor across the added-object conditions. These objects appear in other training tasks but are absent from this task's demonstrations.

We make the following contributions.

\begin{enumerate}
\item \textbf{Relate2Act}, a relationship-conditioned policy that jointly predicts task progress and source and destination objects to condition a shared action decoder throughout long-horizon execution.
\item \textbf{RoboCasa-Relations}, a benchmark for evaluating spatial command execution and generalization to novel combinations of familiar objects and relations.
\item \textbf{An empirical analysis of relational grounding}, showing how explicit object selection improves long-horizon execution and generalization, while identifying task-progress estimation as a key source of failure.
\end{enumerate}

\section{Related Work}
\label{related_work}

\paragraph{Learning long-horizon policies.} Multitask policies learn to execute diverse manipulation tasks from visual observations and task specifications~\cite{shridhar2021cliport,jiang2023vima,brohan2023rt1,ghosh2024octo,brohan2023rt2,kim2024openvla,qi2025ecdiffuser}. For long-horizon tasks, hierarchical approaches guide execution through skill selection and subgoal prediction~\cite{zhu2022buds,wan2024lotus,liang2024skilldiffuser,ma2024hdp}. Scene-grounded frameworks further connect object selection with action generation~\cite{nie2026stack,eze2026unveiler}. Relate2Act grounds each subtask step in the active command and its source and destination objects, whose geometry and requested relation condition the action decoder and connect task progress to the spatial information needed for control.

\paragraph{Grounding objects for control.} Grounding a command connects object descriptions to geometry in the observed scene~\cite{stone2023moo}. VIOLA~\cite{zhu2022viola} reasons over object proposals to identify task-relevant regions for action prediction, and GROOT~\cite{zhu2023groot} uses segmented object-centric point clouds to support transfer across visual changes. Geometric interfaces for manipulation range from 3D scene representations~\cite{shridhar2023peract,goyal2023rvt,gervet2023act3d,ze2024dp3,pmlr-v270-ke25a} to keypoints and point trajectories~\cite{levy2025p3po,haldar2025pointpolicy,singh2026afford2act,bharadhwaj2024track2act,manuelli2019kpam,wen2024atm,yuan2025generalflow,xu2025im2flow2act}. Point trajectories also serve as tokens for video action recognition~\cite{kumar2024tats,kumar2025trokens}. Compared with object-centric policies that leave source and destination roles implicit, Relate2Act explicitly selects these objects for the active command and conditions its decoder on their geometry, then recomputes the assignments during inference as object roles change across task stages.

\paragraph{Relations and task progress.} Spatial relations express what a task stage should accomplish without fixing absolute object poses. Prior work uses relational structure to generate object arrangements~\cite{liu2022structformer,liu2023structdiffusion} and ground or verify language-guided plans~\cite{ekpo2026verigraph,lee2025ive,gu2024conceptgraphs,rana2023sayplan,chang2023ovsg}. SORNet predicts spatial predicates and skill preconditions for sequential manipulation~\cite{yuan2022sornet}, while ReKep uses relational keypoint constraints on subgoals and paths to optimize robot actions~\cite{huang2025rekep}. Online progress tracking is also studied in video understanding, through task-graph-constrained parsing of procedural steps~\cite{vidparse} and streaming memory for long videos~\cite{memstream}.Here, relation-status estimates guide command selection, linking task progress to the source--destination geometry and desired relation used to condition a learned action decoder.

\section{Problem Statement}
\label{problem_statement}
We consider multitask imitation learning, where a single policy learns to perform multiple manipulation tasks conditioned on a task description. The training data consists of expert demonstrations \(\mathcal D=\{(\tau,\ell)\}\), where \(\ell\) is the task description and \(\tau=\{(P_t,x_t,a_t)\}_{t=0}^{T}\) records the object-grouped points \(P_t\), robot states \(x_t\), and expert actions \(a_t\).

Given histories \(P_{t-H:t}\), \(x_{t-H:t}\), and task description \(\ell\), the policy samples robot actions
\[
a_t\sim\pi_\theta(\,\cdot\mid P_{t-H:t},x_{t-H:t},\ell),
\]
where \(H+1\) is the history length and \(\theta\) denotes policy parameters shared across tasks. Tasks may require several manipulation stages, with different objects becoming relevant as execution progresses. The task is completed if the policy successfully manipulates scene objects to get to the goal defined by the language instruction.
\section{Method}
\label{sec_method}

Relate2Act (Figure~\ref{fig:approach}) uses a relationship encoder (Section~\ref{subsec_relationship_encoder}) to predict the active command and its source and destination objects from object-point trajectories, an ordered command list, and robot state. These predictions define the relationship state (Section~\ref{subsec_relationship_state}), which determines the objects and relation that condition the diffusion action decoder (Section~\ref{subsec_action_decoder}). After executing a prefix of each action chunk, the policy updates its observations and recomputes the relationship state. Section~\ref{subsec_relation_supervision_data} describes how we obtain supervision for the relationship encoder.

\subsection{Relationship State}
\label{subsec_relationship_state}

The task description $\ell$ is an ordered command sequence $C=(c_1,\ldots,c_N)$, where $j$ indexes commands and $c_j=(\ell_j^{\mathrm{src}},w_j,\ell_j^{\mathrm{dst}})$ specifies the source description \(\ell_j^{\mathrm{src}}\), destination description \(\ell_j^\mathrm{dst}\) and a desired relation \(w_j\). Each command specifies one manipulation subtask, whose source is the object to manipulate and whose destination is its spatial reference.

The relationship encoder predicts the relation state $r_t$, defined as

\begin{equation}
\label{eq:relationship_state}
r_t=(k_t,s_t,d_t)
=f_\phi(P_{t-H:t},x_{t-H:t},C),
\end{equation}

where $t$ indexes observation time, $P_{t-H:t}$ and $x_{t-H:t}$ are object-point and robot-state histories over $H+1$ frames, $\phi$ denotes encoder parameters, $k_t$ is the active command index, and $s_t,d_t$ are the indices of its source and destination objects. The selected relation $w_{k_t}$ completes the source--relation--destination tuple $(s_t,w_{k_t},d_t)$ for action generation.

\subsection{Relationship Encoder}
\label{subsec_relationship_encoder}

The encoder first builds joint features for the scene and commands, then predicts the relationship state through four heads. A predicate head estimates whether each commanded relation holds, which helps the command head identify the active command. Separate source and destination heads, which are grounded by the selected command, then predict the step-relevant objects.

A transformer jointly encodes object-point histories, robot state, and commands with positional embeddings to produce features $h_{t,j}^{\mathrm{cmd}}$ for command $j$, $h_{t,i}^{\mathrm{obj}}$ for object $i$, and a summary feature $h_t^{\mathrm{sum}}$ from a learned summary token.

The predicate head $F_{\mathrm{pred}}$ combines each command's features with  scene summary to predict a relation-status logit
\begin{equation}
\label{eq:predicate_prediction}
u_{t,j}=F_{\mathrm{pred}}([h_{t,j}^{\mathrm{cmd}},h_t^{\mathrm{sum}}]),
\end{equation}
where $[\cdot]$ denotes concatenation. These logits estimate which commanded relations currently hold. Relation-status predictions provide relational evidence about task progress, which the command head interprets together with command order and observation history. Because later manipulation can undo an earlier relation, a false predicate does not necessarily indicate an unfinished command.

We add an embedding of each logit to its command feature, then apply attention across commands to incorporate the relation-status estimates into command selection
\begin{equation}
\label{eq:command_features}
\begin{aligned}
\tilde h_{t,j}^{\mathrm{cmd}}&=h_{t,j}^{\mathrm{cmd}}+E(\operatorname{sg}(u_{t,j})),\\
\bar h_{t,1:N}^{\mathrm{cmd}}&=\operatorname{Attn}_{\mathrm{cmd}}(\tilde h_{t,1:N}^{\mathrm{cmd}}),
\end{aligned}
\end{equation}
where $E$ is a learned linear embedding, $\operatorname{sg}$ stops gradients through the logit, and $\operatorname{Attn}_{\mathrm{cmd}}$ is a transformer layer over commands.

The command head $F_{\mathrm{cmd}}$ scores each updated command feature together with the scene summary and selects the active command
\begin{equation}
\label{eq:command_progress}
k_t=\arg\max_j F_{\mathrm{cmd}}([\bar h_{t,j}^{\mathrm{cmd}},h_t^{\mathrm{sum}}]).
\end{equation}
This index selects the command supplying the requested relation and object-selection query.

For the predicted command $k_t$, we form an object-selection query $q_t=h_t^{\mathrm{sum}}+F_q(h_{t,k_t}^{\mathrm{cmd}})$, where $F_q$ is a learned linear projection. The source and destination heads score each object from $[q_t,h_{t,i}^{\mathrm{obj}}]$, then independently select their highest-scoring objects as $s_t$ and $d_t$, respectively.

The encoder loss is
\begin{equation}
\label{eq:relationship_loss}
\mathcal L_{\mathrm{rel}}
=\mathcal L_{\mathrm{cmd}}
+\mathcal L_{\mathrm{src}}
+\mathcal L_{\mathrm{dst}}
+\lambda_{\mathrm{pred}}\mathcal L_{\mathrm{pred}},
\end{equation}

where $\mathcal L_{\mathrm{cmd}}$, $\mathcal L_{\mathrm{src}}$, and $\mathcal L_{\mathrm{dst}}$ are cross-entropies for command and object selection, and $\mathcal L_{\mathrm{pred}}$ is binary cross-entropy for relation status with weight $\lambda_{\mathrm{pred}}$. Object selection uses the demonstrated command index during encoder training, while decoder training and inference use the encoder's predictions after its parameters are frozen.

\subsection{Relationship-Conditioned Action Decoder}
\label{subsec_action_decoder}

The decoder uses the selected objects' centroid and axis-aligned extent histories, robot state, and relation to form the grounding context $g_t$, defined as

\begin{equation}
\label{eq:decoder_context}
\begin{aligned}
g_t=\big[&x_{t-H:t},\,
\mu^{s_t}_{t-H:t},\,b^{s_t}_{t-H:t},\\
&\mu^{d_t}_{t-H:t},\,b^{d_t}_{t-H:t},\,
\operatorname{onehot}(w_{k_t})\big],
\end{aligned}
\end{equation}

where $\mu^i_{t-H:t}$ and $b^i_{t-H:t}$ denote object $i$'s centroid and extent histories. The axis-aligned extent measures the object's size along each robot base frame axis as its maximum minus minimum point coordinate. Here, $\operatorname{onehot}(w_{k_t})$ encodes the relation, and $[\cdot]$ concatenates flattened histories. Once the encoder identifies the source and destination, their centroid and extent histories describe the positions, sizes, and motion of the selected objects. We use these quantities as a compact spatial interface for action generation, while the encoder handles object identification and command selection.

Following Diffusion Policy~\cite{chi2023diffusion}, we use a conditional diffusion decoder to predict an $L$-step action chunk $A_t=(a_t,\ldots,a_{t+L-1})$. Learned projection MLPs map $g_t$ to the decoder conditioning embedding $z_t$, encoding the selected geometry, robot-state history, and requested relation. This embedding combines with the diffusion-step embedding to predict channel-wise scales and biases for convolutional features in each temporal U-Net residual block through FiLM~\cite{perez2018film} conditioning. The U-Net predicts added noise during training and iteratively denoises a Gaussian sample into action chunk $A_t$ during inference.

Decoder training constructs $g_t$ from the frozen encoder's predictions. During inference, we update the object-point and robot-state histories after executing a prefix of $A_t$, then recompute $r_t$ to predict the next action chunk. Architecture and optimization details are in the supplement.

\subsection{Relationship Supervision}
\label{subsec_relation_supervision_data}

Training the relationship encoder requires labels for the active command, source and destination objects, and whether each commanded relation holds. Simulation demonstrations provide command and object-role labels through recorded metadata. For real-world demonstrations, track-based recovery identifies the source from object motion and the destination from its placement and requested relation, without manual per-frame annotation. We derive per-frame relation-status labels by applying spatial predicates to object geometry. For articulated relations without a geometric predicate, recorded command progress supplies completion targets. The supplementary material details the recovery procedure.

\section{RoboCasa-Relations}
\label{sec:robocasa_relations}

Evaluating relationship-conditioned control requires tasks in which the active command, the objects it refers to, and scene geometry change together, alongside tests of reusing objects and relations in new assignments. We introduce RoboCasa-Relations in RoboCasa kitchens~\cite{robocasa2024} to provide these tests in a shared framework. Its 55 base tasks contain one to four ordered subtasks over six spatial relations. Some tasks place several objects relative to the same destination, while others manipulate the same object more than once. Later subtasks may intentionally change an earlier placement, so the policy must follow command progress to identify the next spatial goal. Scene variants add objects irrelevant to the requested commands, testing source and destination selection among distractors.

The evaluation separates three capabilities. Trained tasks test execution from new object placements, held-out orders test sequencing of familiar commands, and novel combinations test source--relation--destination assignments absent from training while each individual element remains familiar. Full-task success requires completing every subtask in the requested order. The supplementary \emph{RoboCasa-Relations Benchmark} section details task construction, scene splits, success checks, and observations.

\section{Experiments}
\label{sec_experiments}

We evaluate long-horizon manipulation and generalization across object--relation assignments, command orders, and surrounding objects. RoboCasa-Relations tests these capabilities through the splits defined in Section~\ref{sec:robocasa_relations}. We additionally evaluate ten real-world tasks with one to three subtasks on a UR5e arm, spatial disambiguation and sequential manipulation in LIBERO-Spatial and LIBERO-10~\cite{liu2023libero}, and 24 RoboCasa-Atomic~\cite{robocasa2024} tasks covering pick-and-place and articulated manipulation.

\paragraph{Inputs and comparisons.} We compare ACT~\cite{zhao2023act}, Diffusion Policy (DP)~\cite{chi2023diffusion}, DP3~\cite{ze2024dp3}, MT-ACT~\cite{bharadhwaj2023roboagent}, and BAKU~\cite{haldar2024baku}, with benchmark-specific sets in Table~\ref{tab:main}. Within each observation setting, point-based methods share demonstrations, task instructions, object points, and robot state, using perception adapters that preserve their action models. In simulation, we adapt 3D Diffuser Actor (3DDA)~\cite{pmlr-v270-ke25a} to shared object-point inputs. In real-world evaluation, we retain its native RGB-D frontend from the same camera, preserving the pretrained CLIP visual features that a points-only adaptation would remove. All real-world methods train on 300 demonstrations and undergo 100 evaluation trials. We use SAM3~\cite{carion2025sam3segmentconcepts} for object detection, and Track-On2~\cite{aydemir2025trackon2} to track the detected objects for the point-based methods.

Simulation compares tracked points with simulator points. Initial instance association uses simulator geometry in the tracked setting, which also retains simulator geometry for RoboCasa-Atomic fixtures and articulated parts and specified LIBERO-10 slots. RoboCasa-Relations uses three tracked-point seeds and five simulator-point seeds, LIBERO uses five seeds, and Robocasa-Atomic uses three. Missing trials and initialization failures count as failures.

\paragraph{Measurements and controls.} We evaluate each final checkpoint by full-task success. For simulation, we average the success rates across training seeds and report their sample standard deviations in the supplement. Conditional subtask completion measures the probability of completing a subtask given completion of all preceding subtasks. Decoder and training ablations use five seeds and simulator points on RoboCasa-Relations. The supplement details perception adaptations, training protocols, and metrics.

\paragraph{Language-model interface.}
\label{subsec_llm_bridge}

We expose the same object--relation conditioning to a high-level vision-language planner. The planner supplies \texttt{execute(source, relation, destination)} from the instruction and an annotated image. These selections replace the encoder's predictions and remain fixed for the request, while $g_t$ updates from the selected geometry and robot state at each replan.

\section{Results and Discussion}
\label{sec:results}

\subsection{Long-horizon execution}
\label{subsec:long_horizon}

\begin{figure}[t]
    \centering
    \includegraphics[width=\linewidth]{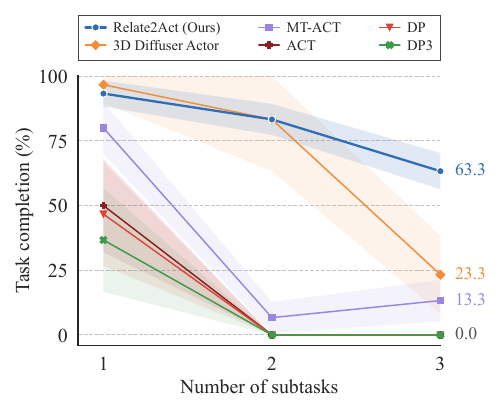}
    \caption{\textbf{Task completion by task length.} Full-task success on real-world tasks with one, two, or three subtasks. Lines connect mean success rates, while shading shows sample standard deviation across the four, three, and three tasks in the respective groups, clipped to 0--100\%.}
    \label{fig:real_world_command_count}
\end{figure}

We evaluate how Relate2Act's advantage changes with task length on real-world tasks and RoboCasa-Relations, then examine sequential completion in LIBERO-10. The real-world comparison locates the clearest benefit in longer tasks. Relate2Act and 3D Diffuser Actor both achieve 83.3\% success on two-subtask tasks, and 3D Diffuser Actor slightly leads on one-subtask tasks, at 95.0\% vs. 92.5\% for Relate2Act. On three-subtask tasks, however, Relate2Act achieves 63.3\% success vs. 23.3\% for 3D Diffuser Actor, a 40-point advantage that raises overall success to 81\% vs. 70\% for 3D Diffuser Actor (Table~\ref{tab:main} and Figure~\ref{fig:real_world_command_count}). Similar performance on shorter tasks thus gives way to a substantial advantage on longer sequences.

RoboCasa-Relations shows this sequential-execution advantage under both observation settings. With tracked points, Relate2Act achieves 78.9\% overall success vs. 46.0\% for 3D Diffuser Actor, the strongest baseline, with three-subtask success of 45.1\% vs. 7.6\% for 3D Diffuser Actor (Table~\ref{tab:main} and supplementary task-length results). The 3D Diffuser Actor completes 65.1\% of single-subtask tasks but only 7.6\% of three-subtask tasks, locating its main difficulty in sequential execution. With simulator points, Relate2Act completes 68.2\% of three-subtask tasks vs. 12.1\% for MT-ACT, the strongest baseline in this setting. This long-horizon advantage persists with simulator geometry.

Conditional completion on LIBERO-10 distinguishes starting successfully from continuing after the first manipulation. Across its nine two-subtask tasks with tracked points, Relate2Act completes the first subtask in 97.9\% of trials vs. DP3's 87.3\%, then completes the second given the first in 85.8\% of trials vs. DP3's 76.2\%. This advantage reflects both a more reliable start and continuation, consistent with its 85.1\% full-task success on LIBERO-10 vs. DP3's 68.2\% (Table~\ref{tab:main}).

The interface also supports spatial disambiguation and articulated manipulation. With tracked points, Relate2Act achieves 92.9\% on LIBERO-Spatial, exceeding DP3 by 4.6 points. On RoboCasa-Atomic with tracked objects and simulator fixtures, it reaches 49.2\% vs. DP3's 42.6\% (Table~\ref{tab:main}), extending its applicability beyond spatial placements. With simulator points, Relate2Act achieves 56.6\% on RoboCasa-Atomic vs. 48.4\% for 3D Diffuser Actor, the strongest baseline in that setting.

\newcommand{\z}{\phantom{0}}
\begin{table*}[t]
\captionsetup{justification=raggedright,singlelinecheck=false}
\footnotesize
\setlength{\tabcolsep}{3pt}
\renewcommand{\arraystretch}{1.10}
\newcommand{\panelcaption}[2]{%
    \begin{minipage}[t][89pt][t]{\linewidth}
        \captionof{table}{#1}\label{#2}
    \end{minipage}\par\nointerlineskip}
\begin{minipage}[t]{0.256\textwidth}
    \vspace{0pt}
    \panelcaption{\textbf{Generalization on RoboCasa-Relations.} We average full-task success (\%) across training seeds. Each seed contributes 160 trials with novel combinations of familiar objects and relations and 406 trials with held-out command orders.}{tab:compositional}
    \scriptsize
\begin{tabular*}{\linewidth}[t]{@{\extracolsep{\fill}}lcc@{}}
\toprule
Method & \shortstack{Novel\\comb.} & \shortstack{Held-out\\orders} \\
\noalign{\vskip1.87pt}
\midrule
\multicolumn{3}{@{}l@{}}{\textit{Simulator points (5 seeds)}} \\
ACT & \z1.9 & \z0.2 \\
BAKU & \z1.4 & \z0.0 \\
DP & \z1.6 & \z0.3 \\
DP3 & \z2.1 & \z0.1 \\
MT-ACT & \z5.9 & \z1.9 \\
3DDA & 12.1 & \z1.2 \\
\textbf{Relate2Act} & \textbf{47.4} & \textbf{41.7} \\
\midrule
\multicolumn{3}{@{}l@{}}{\textit{Tracked points (3 seeds)}} \\
Relate2Act & 37.7 & 29.4 \\
\bottomrule
        \end{tabular*}
\end{minipage}\hfill
\begin{minipage}[t]{0.315\textwidth}
    \vspace{0pt}
    \panelcaption{\textbf{Decoder and training ablations.} We average full-task success (\%) over five training seeds on RoboCasa-Relations with simulator points. The ACT decoder uses ACT's action model with our frozen encoder and selected-object geometry. Joint training uses soft selection.}{tab:suite_controls}
\begin{tabular*}{\linewidth}[t]{@{\extracolsep{\fill}}lccc@{}}
\toprule
Variant & \shortstack{Trained\\tasks} & \shortstack{Held-out\\orders} & \shortstack{Novel\\comb.} \\
\midrule
ACT baseline & 10.7 & \z0.2 & \z1.9 \\[2.12pt]
ACT decoder & 66.0 & 13.7 & 27.9 \\[2.12pt]
\textbf{Relate2Act} & 88.2 & 41.7 & 47.4 \\[2.12pt]
\midrule
Soft selection & 89.1 & 43.0 & 45.9 \\[2.12pt]
Joint training & 90.3 & 38.6 & 39.5 \\[2.12pt]
Concatenation & 89.5 & 42.6 & 45.4 \\[2.12pt]
All objects + flags & 81.1 & 27.0 & 34.6 \\[2.12pt]
\bottomrule
        \end{tabular*}
\end{minipage}\hfill
\begin{minipage}[t]{0.38\textwidth}
    \vspace{0.19pt}
    \centering
    \includegraphics[width=\linewidth,trim=0 0 0 6bp,clip]{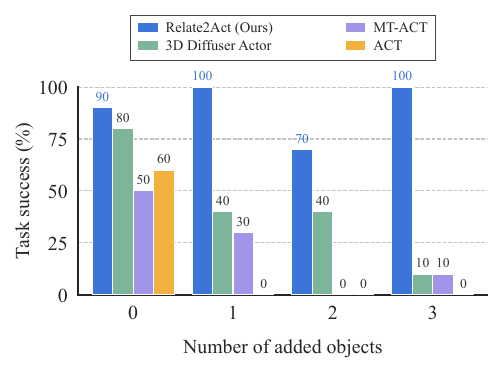}
    \captionsetup{skip=11.68pt}
    \captionof{figure}{\textbf{Robustness to added objects.} Each bar gives the percentage of ten trials in which the robot placed the cup on the plate. The added objects appear in demonstrations of other tasks and are absent from cup-on-plate demonstrations. The zero-object condition uses the original evaluation trials.}
    \label{fig:distractor_robustness}
\end{minipage}
\end{table*}

\subsection{Generalization and object selection}
\label{subsec:generalization}

We test whether the policy can reuse familiar objects and relations in new assignments, follow changed command orders, and execute an unchanged command when additional objects alter the scene. RoboCasa-Relations separates the first two capabilities, while the real-world added-object experiment tests the third. We then test how conditioning the decoder on the selected objects contributes to these capabilities.

Strong trained-task performance does not by itself ensure transfer to new object--relation assignments. With simulator points, 3D Diffuser Actor achieves 42.0\% on trained tasks but only 12.1\% on tasks containing novel combinations, whereas Relate2Act completes 47.4\% of these tasks (Table~\ref{tab:compositional}). Relate2Act also completes 37.7\% of novel-combination tasks with tracked points. Executing these novel source--relation--destination triples demonstrates reuse of familiar elements beyond their training assignments. With simulator points, Relate2Act completes the novel command in 60.1\% of trials, but completes the entire task in 47.4\%. In some trials, the policy therefore completes the novel command and fails on a subsequent subtask.

Held-out command orders expose a separate sequencing challenge. With simulator points, Relate2Act achieves 41.7\% full-task success vs. 1.9\% for MT-ACT. With tracked points, Relate2Act achieves 29.4\%. To test whether generalization depends on representing commands individually, we replace the per-command inputs with a single sentence representation. With simulator points, this configuration retains 86.8\% trained-task success, but its success falls to 2.1\% on held-out orders and 9.8\% on novel combinations. Explicit command structure therefore has its strong benefit when the policy must generalize to novel settings.

In the real world, Relate2Act maintains 90\% success when new objects change the scene beyond the scene configuration the policy saw in training for the task. Keeping the single-step task cup-on-plate unchanged and adding up to three objects yields 90\% success across 30 trials, matching its success without added objects. On the other hand, 3D Diffuser Actor falls from 80\% to 30\% (Figure~\ref{fig:distractor_robustness}). The added objects appear in other training tasks, are visually distinct from the cup, and were absent from this task's demonstrations. This tests whether the learned manipulation remains effective as the surrounding object set changes. Relate2Act's decoder continues to receive the correct grounding, preserving its task-relevant context and consequently success across scene changes.

The all-object control tests whether identifying the participants is sufficient when the decoder still receives the surrounding objects. We replace selected-pair conditioning with every object's centroid and extent, tagged with source and destination flags and pooled into a context of the same width. Success falls by 7.1 points on trained tasks, 14.7 on held-out orders, and 12.8 on novel combinations (Table~\ref{tab:suite_controls}). Although the pooled features include the relevant geometry and both role flags, the decoder achieves higher success when it receives the selected source and destination geometry explicitly, especially on held-out orders and novel combinations.
\looseness=-1

On three-subtask RoboCasa-Relations tasks with simulator points, first-subtask completion is similar at approximately 97\% with selected-pair conditioning and 94\% with all-object conditioning. The advantage grows on later subtasks, where selected-pair conditioning achieves conditional completion rates of 86\% on the second subtask and 82\% on the third, compared with 68\% and 70\% for all-object conditioning. Restricting the decoder to the selected participants therefore helps the policy continue successfully after earlier manipulations have changed the scene.

\subsection{Decoder and training choices}
\label{subsec:ablations}

Decoder-transfer and training controls on RoboCasa-Relations with simulator points distinguish the contributions of relationship conditioning, the action model, and encoder optimization. Replacing ACT's  conditioning with our frozen relationship encoder and the same construction of the conditioning vector raises trained-task success from 10.7\% to 66.0\% and novel-combination success from 1.9\% to 27.9\%, while retaining ACT's CVAE and native training objective (Table~\ref{tab:suite_controls}). Relationship conditioning therefore benefits both decoder families. The diffusion decoder provides an additional sequential-execution advantage, exceeding the relationship-conditioned ACT decoder by 6.3 points on one-subtask tasks and 40.3 points on three-subtask tasks.

Encoder optimization affects transfer differently from trained-task execution. Compared with freezing the encoder, joint encoder--decoder training raises trained-task success from 89.1\% to 90.3\%, but reduces held-out-order success from 43.0\% to 38.6\% and novel-combination success from 45.9\% to 39.5\%. Freezing the separately supervised encoder better preserves transfer in this comparison, despite the improvement on trained tasks.

Other implementation choices have similar measured performance. Softmax-weighted object geometry performs similarly to hard selection, as does concatenation in place of FiLM conditioning. Together with the all-object control, this locates the clearer benefit in which objects condition the decoder, with multiple effective ways of selecting and incorporating their geometry.

\subsection{Policy-training efficiency}
\label{subsec:policy_budgets}

We vary policy-training budgets on RoboCasa-Relations with simulator points to measure how fast successful execution emerges and which task lengths benefit from updates.

\begin{figure}[t]
    \centering
    \includegraphics[width=\linewidth]{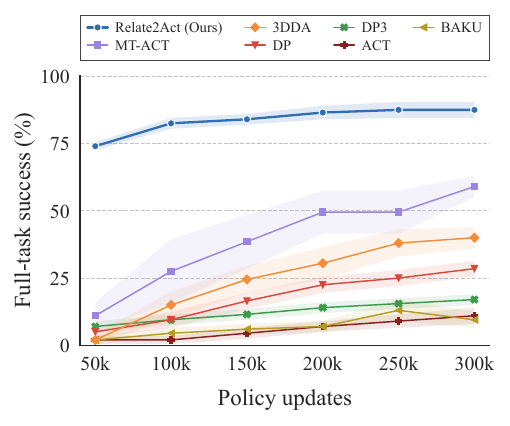}
    \caption{\textbf{Relationship grounding reduces the policy-training budget.} Curves show mean trained-task success across three training seeds with simulator points. Shading spans one sample standard deviation on either side of the mean. Policy updates exclude frozen-encoder pretraining.}
    \label{fig:policy_budget}
\end{figure}

Relate2Act reaches 74.0\% full-task success after 50k policy updates, exceeding every baseline at 300k updates, where MT-ACT reaches 59.1\% (Figure~\ref{fig:policy_budget}). This comparison measures policy-training updates and excludes the relationship encoder's separate pretraining, so it establishes an advantage in policy-training efficiency without measuring total training cost. The encoder remains frozen across budgets, with training schedules detailed in the supplement.

Training for a longer budget improved task completion rates in longer task sequences. Training to 300k updates improved the two-step task completion rate from 71.3\% to 88.7\%, and the three-step success rate from 38.4\% to 69.5\%.

\subsection{Progress estimation during execution}
\label{subsec:progress}

We examine whether accurate grounding on demonstration frames remains accurate during execution, measuring encoder predictions and their relationship to completion on RoboCasa-Relations. We rerun 135 trials with tracked points and 135 with simulator points, checking the encoder's active-command, source, and destination predictions at each replanning step. We then examine failed trials to determine whether an encoder error preceded failure.

Active-command accuracy reaches 99.5\% on held-out validation frames but falls during tracked-point execution to 92.0\% on trained tasks, 65.2\% on held-out orders, and 80.8\% on novel combinations. Destination accuracy does not show the same drop in accuracy, maintaining 97--100\% across the evaluated settings and splits, while source accuracy also decreases on held-out orders, reaching 56.9\% with tracked points. Near-perfect command prediction on demonstration frames therefore does not carry over to execution, exposing a progress-estimation difficulty that offline accuracy obscures.

Among trials that fail again when rerun, an encoder error precedes failure in 93\%, 100\%, and 89\% of tracked-point trials on trained tasks, held-out orders, and novel combinations, respectively. The first encoder error is most often an incorrect active command. An incorrect active command can change both object selection and the requested relation, linking progress errors to the controller's next manipulation. These observations identify progress estimation during execution as a priority for improving reliability.

\section{Limitations}
\label{sec:limitations}

Relate2Act outperforms the baselines, but command-progress errors still cause rollout failures, showing the need for better progress estimation under rollout shift. Additionally, Relate2Act relies on object detections and persistent point tracks, so missed objects and tracking drift can lead to incorrect relationship grounding and action predictions. Extending the framework to dexterous manipulation would test whether object--relation conditioning can guide skills such as reorienting an object within the grasp.

\section{Conclusion}
\label{sec:conclusion}

Relate2Act predicts the active command and its source and destination objects at each stage of a task, giving the action decoder the geometry it needs as the task progresses. This improves long-horizon execution, generalization to novel object--relation combinations, and robustness to added objects. Adding our relationship encoder to ACT raises its success rate on trained RoboCasa-Relations tasks from 10.7\% to 66.0\%. The interface makes the policy more interpretable by exposing its choice of command, source, and destination, so we can inspect a failed rollout and pinpoint when a grounding error first occurred. A large vision-language model can draw on its world knowledge and language understanding to ground the small policy by choosing the next command and its objects, while the small policy uses their geometry to control the robot at a higher frequency.

\section*{LLM Usage Statement}

Large language models were used to assist with code development, manuscript drafting, language refinement, and structural editing. The authors reviewed, revised, and verified all AI-assisted contributions and validated the technical claims, experimental results, interpretations, and final manuscript. The authors take full responsibility for the content and integrity of the work.

\section*{Acknowledgments}

This work was partially supported by NSF CAREER Award \#2238769, an AIM Seed Grant, and Directed Funding from Apple to AS.
The U.S. Government is authorized to reproduce and distribute reprints for Governmental purposes notwithstanding any copyright annotation thereon.
The views and conclusions contained herein are those of the authors and should not be interpreted as necessarily representing the official policies or endorsements, either expressed or implied, of NSF or the U.S. Government.
The authors wish to thank Ruoshi Liu and Mara Levy for helpful discussions.

{
    \small
    \bibliographystyle{ieeenat_fullname}
    \bibliography{main}

@String(CVPR= {IEEE Conf. Comput. Vis. Pattern Recog.})

@String(ICCV= {Int. Conf. Comput. Vis.})

@String(ECCV= {Eur. Conf. Comput. Vis.})

@String(AAAI = {AAAI})

@String(CVPR  = {CVPR})

@String(ICCV  = {ICCV})

@String(ECCV  = {ECCV})

@inproceedings{robocasa2024,
  title={{RoboCasa}: Large-Scale Simulation of Everyday Tasks for Generalist Robots},
  author={Soroush Nasiriany and Abhiram Maddukuri and Lance Zhang and Adeet Parikh and Aaron Lo and Abhishek Joshi and Ajay Mandlekar and Yuke Zhu},
  booktitle={Robotics: Science and Systems (RSS)},
  year={2024}
}

@article{zhu2022viola,
  title={{VIOLA}: Imitation Learning for Vision-Based Manipulation with Object Proposal Priors},
  author={Zhu, Yifeng and Joshi, Abhishek and Stone, Peter and Zhu, Yuke},
  journal={6th Annual Conference on Robot Learning (CoRL)},
  year={2022}
}

@inproceedings{zhu2023groot,
  title={Learning generalizable manipulation policies with object-centric {3D} representations},
  author={Zhu, Yifeng and Jiang, Zhenyu and Stone, Peter and Zhu, Yuke},
  booktitle={7th Annual Conference on Robot Learning},
  year={2023}
}

@INPROCEEDINGS{zhao2023act,
    AUTHOR    = {Tony Z. Zhao AND Vikash Kumar AND Sergey Levine AND Chelsea Finn},
    TITLE     = {{Learning Fine-Grained Bimanual Manipulation with Low-Cost Hardware}},
    BOOKTITLE = {Proceedings of Robotics: Science and Systems},
    YEAR      = {2023},
    ADDRESS   = {Daegu, Republic of Korea},
    MONTH     = {July},
    DOI       = {10.15607/RSS.2023.XIX.016}
}

@INPROCEEDINGS{chi2023diffusion,
    AUTHOR    = {Cheng Chi AND Siyuan Feng AND Yilun Du AND Zhenjia Xu AND Eric Cousineau AND Benjamin CM Burchfiel AND Shuran Song},
    TITLE     = {{Diffusion Policy: Visuomotor Policy Learning via Action Diffusion}},
    BOOKTITLE = {Proceedings of Robotics: Science and Systems},
    YEAR      = {2023},
    ADDRESS   = {Daegu, Republic of Korea},
    MONTH     = {July},
    DOI       = {10.15607/RSS.2023.XIX.026}
}

@INPROCEEDINGS{ze2024dp3,
    AUTHOR    = {Yanjie Ze AND Gu Zhang AND Kangning Zhang AND Chenyuan Hu AND Muhan Wang AND Huazhe Xu},
    TITLE     = {{3D Diffusion Policy: Generalizable Visuomotor Policy Learning via Simple 3D Representations}},
    BOOKTITLE = {Proceedings of Robotics: Science and Systems},
    YEAR      = {2024},
    ADDRESS   = {Delft, Netherlands},
    MONTH     = {July},
    DOI       = {10.15607/RSS.2024.XX.067}
}

@inproceedings{liu2023libero,
 author = {Liu, Bo and Zhu, Yifeng and Gao, Chongkai and Feng, Yihao and Liu, Qiang and Zhu, Yuke and Stone, Peter},
 booktitle = {Advances in Neural Information Processing Systems},
 doi = {10.52202/075280-1939},
 editor = {A. Oh and T. Naumann and A. Globerson and K. Saenko and M. Hardt and S. Levine},
 pages = {44776--44791},
 publisher = {Curran Associates, Inc.},
 title = {{LIBERO}: Benchmarking Knowledge Transfer for Lifelong Robot Learning},
 url = {https://proceedings.neurips.cc/paper_files/paper/2023/file/8c3c666820ea055a77726d66fc7d447f-Paper-Datasets_and_Benchmarks.pdf},
 volume = {36},
 year = {2023}
}

@InProceedings{pmlr-v270-ke25a,
  title = 	 {{3D Diffuser Actor}: Policy Diffusion with {3D} Scene Representations},
  author =       {Ke, Tsung-Wei and Gkanatsios, Nikolaos and Fragkiadaki, Katerina},
  booktitle = 	 {Proceedings of The 8th Conference on Robot Learning},
  pages = 	 {1949--1974},
  year = 	 {2025},
  editor = 	 {Agrawal, Pulkit and Kroemer, Oliver and Burgard, Wolfram},
  volume = 	 {270},
  series = 	 {Proceedings of Machine Learning Research},
  month = 	 {06--09 Nov},
  publisher =    {PMLR},
  url = 	 {https://proceedings.mlr.press/v270/ke25a.html}
}

@misc{bharadhwaj2023roboagent,
                            title={{RoboAgent}: Generalization and Efficiency in Robot Manipulation via Semantic Augmentations and Action Chunking},
                            author={Homanga Bharadhwaj and Jay Vakil and Mohit Sharma and Abhinav Gupta and Shubham Tulsiani and Vikash Kumar},
                            year={2023},
                            eprint={2309.01918},
                            archivePrefix={arXiv},
                            primaryClass={cs.RO}
                      }

@InProceedings{perez2018film,
  title={{FiLM}: Visual Reasoning with a General Conditioning Layer},
  author={Ethan Perez and Florian Strub and Harm de Vries and Vincent Dumoulin and Aaron C. Courville},
  booktitle={AAAI},
  year={2018}
}

@misc{carion2025sam3segmentconcepts,
      title={{SAM 3}: Segment Anything with Concepts},
      author={Nicolas Carion and Laura Gustafson and Yuan-Ting Hu and Shoubhik Debnath and Ronghang Hu and Didac Suris and Chaitanya Ryali and Kalyan Vasudev Alwala and Haitham Khedr and Andrew Huang and Jie Lei and Tengyu Ma and Baishan Guo and Arpit Kalla and Markus Marks and Joseph Greer and Meng Wang and Peize Sun and Roman Rädle and Triantafyllos Afouras and Effrosyni Mavroudi and Katherine Xu and Tsung-Han Wu and Yu Zhou and Liliane Momeni and Rishi Hazra and Shuangrui Ding and Sagar Vaze and Francois Porcher and Feng Li and Siyuan Li and Aishwarya Kamath and Ho Kei Cheng and Piotr Dollár and Nikhila Ravi and Kate Saenko and Pengchuan Zhang and Christoph Feichtenhofer},
      year={2025},
      eprint={2511.16719},
      archivePrefix={arXiv},
      primaryClass={cs.CV},
      url={https://arxiv.org/abs/2511.16719},
}

@article{aydemir2025trackon2,
  title     = {{Track-On2}: Enhancing Online Point Tracking with Memory},
  author    = {Aydemir, G\"orkay and Xie, Weidi and G\"uney, Fatma},
  journal   = {arXiv preprint arXiv:2509.19115},
  year      = {2025}
}

@inproceedings{reimers-gurevych-2019-sentence,
    title = "Sentence-{BERT}: Sentence Embeddings using {S}iamese {BERT}-Networks",
    author = "Reimers, Nils  and
      Gurevych, Iryna",
    editor = "Inui, Kentaro  and
      Jiang, Jing  and
      Ng, Vincent  and
      Wan, Xiaojun",
    booktitle = "Proceedings of the 2019 Conference on Empirical Methods in Natural Language Processing and the 9th International Joint Conference on Natural Language Processing ({EMNLP}-{IJCNLP})",
    month = nov,
    year = "2019",
    address = "Hong Kong, China",
    publisher = "Association for Computational Linguistics",
    url = "https://aclanthology.org/D19-1410/",
    doi = "10.18653/v1/D19-1410",
    pages = "3982--3992"
}

@InProceedings{shridhar2021cliport,
  title = 	 {{CLIPort: What and Where Pathways for Robotic Manipulation}},
  author =       {Shridhar, Mohit and Manuelli, Lucas and Fox, Dieter},
  booktitle = 	 {Proceedings of the 5th Conference on Robot Learning},
  pages = 	 {894--906},
  year = 	 {2022},
  editor = 	 {Faust, Aleksandra and Hsu, David and Neumann, Gerhard},
  volume = 	 {164},
  series = 	 {Proceedings of Machine Learning Research},
  month = 	 {08--11 Nov},
  publisher =    {PMLR},
  url = 	 {https://proceedings.mlr.press/v164/shridhar22a.html}
}

@InProceedings{jiang2023vima,
  title = 	 {{VIMA}: Robot Manipulation with Multimodal Prompts},
  author =       {Jiang, Yunfan and Gupta, Agrim and Zhang, Zichen and Wang, Guanzhi and Dou, Yongqiang and Chen, Yanjun and Fei-Fei, Li and Anandkumar, Anima and Zhu, Yuke and Fan, Linxi},
  booktitle = 	 {Proceedings of the 40th International Conference on Machine Learning},
  pages = 	 {14975--15022},
  year = 	 {2023},
  editor = 	 {Krause, Andreas and Brunskill, Emma and Cho, Kyunghyun and Engelhardt, Barbara and Sabato, Sivan and Scarlett, Jonathan},
  volume = 	 {202},
  series = 	 {Proceedings of Machine Learning Research},
  month = 	 {23--29 Jul},
  publisher =    {PMLR},
  url = 	 {https://proceedings.mlr.press/v202/jiang23b.html}
}

@inproceedings{qi2025ecdiffuser,
    title={{EC}-Diffuser: Multi-Object Manipulation via Entity-Centric Behavior Generation},
    author={Carl Qi and Dan Haramati and Tal Daniel and Aviv Tamar and Amy Zhang},
    booktitle={The Thirteenth International Conference on Learning Representations},
    year={2025},
    url={https://openreview.net/forum?id=o3pJU5QCtv}
    }

@InProceedings{stone2023moo,
  title = 	 {{Open-World Object Manipulation using Pre-Trained Vision-Language Models}},
  author =       {Stone, Austin and Xiao, Ted and Lu, Yao and Gopalakrishnan, Keerthana and Lee, Kuang-Huei and Vuong, Quan and Wohlhart, Paul and Kirmani, Sean and Zitkovich, Brianna and Xia, Fei and Finn, Chelsea and Hausman, Karol},
  booktitle = 	 {Proceedings of The 7th Conference on Robot Learning},
  pages = 	 {3397--3417},
  year = 	 {2023},
  editor = 	 {Tan, Jie and Toussaint, Marc and Darvish, Kourosh},
  volume = 	 {229},
  series = 	 {Proceedings of Machine Learning Research},
  month = 	 {06--09 Nov},
  publisher =    {PMLR},
  url = 	 {https://proceedings.mlr.press/v229/stone23a.html}
}

@InProceedings{yuan2022sornet,
  title = 	 {{SORNet: Spatial Object-Centric Representations for Sequential Manipulation}},
  author =       {Yuan, Wentao and Paxton, Chris and Desingh, Karthik and Fox, Dieter},
  booktitle = 	 {Proceedings of the 5th Conference on Robot Learning},
  pages = 	 {148--157},
  year = 	 {2022},
  editor = 	 {Faust, Aleksandra and Hsu, David and Neumann, Gerhard},
  volume = 	 {164},
  series = 	 {Proceedings of Machine Learning Research},
  month = 	 {08--11 Nov},
  publisher =    {PMLR},
  url = 	 {https://proceedings.mlr.press/v164/yuan22a.html}
}

@inproceedings{liu2022structformer,
    title     = {{StructFormer: Learning Spatial Structure for Language-Guided Semantic Rearrangement of Novel Objects}},
    author    = {Liu, Weiyu and Paxton, Chris and Hermans, Tucker and Fox, Dieter},
    year      = {2022},
    booktitle = {ICRA 2022}
}

@INPROCEEDINGS{liu2023structdiffusion,
    AUTHOR    = {Weiyu Liu AND Yilun Du AND Tucker Hermans AND Sonia Chernova AND Chris Paxton},
    TITLE     = {{StructDiffusion: Language-Guided Creation of Physically-Valid Structures using Unseen Objects}},
    BOOKTITLE = {Proceedings of Robotics: Science and Systems},
    YEAR      = {2023},
    ADDRESS   = {Daegu, Republic of Korea},
    MONTH     = {July},
    DOI       = {10.15607/RSS.2023.XIX.031}
}

@InProceedings{huang2025rekep,
  title = 	 {{ReKep: Spatio-Temporal Reasoning of Relational Keypoint Constraints for Robotic Manipulation}},
  author =       {Huang, Wenlong and Wang, Chen and Li, Yunzhu and Zhang, Ruohan and Fei-Fei, Li},
  booktitle = 	 {Proceedings of The 8th Conference on Robot Learning},
  pages = 	 {4573--4602},
  year = 	 {2025},
  editor = 	 {Agrawal, Pulkit and Kroemer, Oliver and Burgard, Wolfram},
  volume = 	 {270},
  series = 	 {Proceedings of Machine Learning Research},
  month = 	 {06--09 Nov},
  publisher =    {PMLR},
  url = 	 {https://proceedings.mlr.press/v270/huang25g.html}
}

@article{zhu2022buds,
  title={{Bottom-Up Skill Discovery from Unsegmented Demonstrations for Long-Horizon Robot Manipulation}},
  author={Zhu, Yifeng and Stone, Peter and Zhu, Yuke},
  journal={IEEE Robotics and Automation Letters},
  volume={7},
  number={2},
  pages={4126--4133},
  doi={10.1109/LRA.2022.3146589},
  year={2022}
}

@inproceedings{wan2024lotus,
  title={{LOTUS: Continual Imitation Learning for Robot Manipulation Through Unsupervised Skill Discovery}},
  author={Wan, Weikang and Zhu, Yifeng and Shah, Rutav and Zhu, Yuke},
  booktitle={IEEE International Conference on Robotics and Automation (ICRA)},
  year={2024}
}

@InProceedings{liang2024skilldiffuser,
    author    = {Liang, Zhixuan and Mu, Yao and Ma, Hengbo and Tomizuka, Masayoshi and Ding, Mingyu and Luo, Ping},
    title     = {{SkillDiffuser: Interpretable Hierarchical Planning via Skill Abstractions in Diffusion-Based Task Execution}},
    booktitle = {Proceedings of the IEEE/CVF Conference on Computer Vision and Pattern Recognition (CVPR)},
    month     = {June},
    year      = {2024},
    pages     = {16467--16476}
}

@InProceedings{ma2024hdp,
    author    = {Ma, Xiao and Patidar, Sumit and Haughton, Iain and James, Stephen},
    title     = {{Hierarchical Diffusion Policy for Kinematics-Aware Multi-Task Robotic Manipulation}},
    booktitle = {Proceedings of the IEEE/CVF Conference on Computer Vision and Pattern Recognition (CVPR)},
    month     = {June},
    year      = {2024},
    pages     = {18081--18090}
}

@inproceedings{nie2026stack,
  title     = {{Learning Composable Skills by Discovering Spatial and Temporal Structure with Foundation Models}},
  author    = {Nie, Neil and Huang, Wenlong and Mao, Jiayuan and Fei-Fei, Li and Liu, Weiyu and Wu, Jiajun},
  booktitle = {IEEE International Conference on Robotics and Automation (ICRA)},
  year      = {2026}
}

@INPROCEEDINGS{wen2024atm,
    AUTHOR    = {Chuan Wen AND Xingyu Lin AND John Ian Reyes So AND Kai Chen AND Qi Dou AND Yang Gao AND Pieter Abbeel},
    TITLE     = {{Any-point Trajectory Modeling for Policy Learning}},
    BOOKTITLE = {Proceedings of Robotics: Science and Systems},
    YEAR      = {2024},
    ADDRESS   = {Delft, Netherlands},
    MONTH     = {July},
    DOI       = {10.15607/RSS.2024.XX.092}
}

@inproceedings{bharadhwaj2024track2act,
  author    = {Homanga Bharadhwaj and Roozbeh Mottaghi and Abhinav Gupta and Shubham Tulsiani},
  title     = {{Track2Act: Predicting Point Tracks from Internet Videos enables Generalizable Robot Manipulation}},
  booktitle = {European Conference on Computer Vision (ECCV)},
  year      = {2024}
}

@inproceedings{ekpo2026verigraph,
  title={{VeriGraph}: Scene Graphs for Execution Verifiable Robot Planning},
  author={Ekpo, Daniel and Levy, Mara and Suri, Saksham and Huynh, Chuong and Swaminathan, Archana and Shrivastava, Abhinav},
  booktitle={Proceedings of the IEEE International Conference on Robotics and Automation (ICRA)},
  year={2026},
  url={https://verigraph-agent.github.io/}
}

@InProceedings{lee2025ive,
  title={Imagine, Verify, Execute: Memory-guided Agentic Exploration with Vision-Language Models},
  author={Lee, Seungjae and Ekpo, Daniel and Liu, Haowen and Huang, Furong and Shrivastava, Abhinav and Huang, Jia-Bin},
  booktitle={Proceedings of The 9th Conference on Robot Learning},
  pages={4837--4858},
  year={2025},
  editor={Lim, Joseph and Song, Shuran and Park, Hae-Won},
  volume={305},
  series={Proceedings of Machine Learning Research},
  month={27--30 Sep},
  publisher={PMLR},
  url={https://proceedings.mlr.press/v305/lee25b.html}
}

@inproceedings{levy2025p3po,
  title={{P3-PO}: Prescriptive Point Priors for Visuo-Spatial Generalization of Robot Policies},
  author={Levy, Mara and Haldar, Siddhant and Pinto, Lerrel and Shrivastava, Abhinav},
  booktitle={IEEE International Conference on Robotics and Automation (ICRA)},
  year={2025},
  url={https://point-priors.github.io/}
}

@misc{singh2026afford2act,
      title={{AFFORD2ACT}: How Far Can Sparse Keypoints Go for Robot Manipulation?},
      author={Anukriti Singh and Kasra Torshizi and Khuzema Habib and Kelin Yu and Ruohan Gao and Pratap Tokekar},
      year={2026},
      eprint={2510.01433},
      archivePrefix={arXiv},
      primaryClass={cs.RO},
      url={https://arxiv.org/abs/2510.01433},
}

@INPROCEEDINGS{brohan2023rt1,
    AUTHOR    = {Anthony Brohan AND Noah Brown AND Justice Carbajal AND Yevgen Chebotar AND Joseph Dabis AND Chelsea Finn AND Keerthana Gopalakrishnan AND Karol Hausman AND Alexander Herzog AND Jasmine Hsu AND Julian Ibarz AND Brian Ichter AND Alex Irpan AND Tomas Jackson AND Sally Jesmonth AND Nikhil Joshi AND Ryan Julian AND Dmitry Kalashnikov AND Yuheng Kuang AND Isabel Leal AND Kuang-Huei Lee AND Sergey Levine AND Yao Lu AND Utsav Malla AND Deeksha Manjunath AND Igor Mordatch AND Ofir Nachum AND Carolina Parada AND Jodilyn  Peralta AND Emily Perez AND Karl Pertsch AND Jornell  Quiambao AND Kanishka Rao AND Michael S Ryoo AND Grecia  Salazar AND Pannag R Sanketi AND Kevin  Sayed AND Jaspiar  Singh AND Sumedh  Sontakke AND Austin  Stone AND Clayton  Tan AND Huong  Tran AND Vincent Vanhoucke AND Steve  Vega AND Quan H Vuong AND Fei Xia AND Ted Xiao AND Peng Xu AND Sichun Xu AND Tianhe Yu AND Brianna  Zitkovich},
    TITLE     = {{RT-1: Robotics Transformer for Real-World Control at Scale}},
    BOOKTITLE = {Proceedings of Robotics: Science and Systems},
    YEAR      = {2023},
    ADDRESS   = {Daegu, Republic of Korea},
    MONTH     = {July},
    DOI       = {10.15607/RSS.2023.XIX.025},
  url = {https://www.roboticsproceedings.org/rss19/p025.html}
}

@InProceedings{brohan2023rt2,
  title = 	 {{RT-2: Vision-Language-Action Models Transfer Web Knowledge to Robotic Control}},
  author =       {Zitkovich, Brianna and Yu, Tianhe and Xu, Sichun and Xu, Peng and Xiao, Ted and Xia, Fei and Wu, Jialin and Wohlhart, Paul and Welker, Stefan and Wahid, Ayzaan and Vuong, Quan and Vanhoucke, Vincent and Tran, Huong and Soricut, Radu and Singh, Anikait and Singh, Jaspiar and Sermanet, Pierre and Sanketi, Pannag R. and Salazar, Grecia and Ryoo, Michael S. and Reymann, Krista and Rao, Kanishka and Pertsch, Karl and Mordatch, Igor and Michalewski, Henryk and Lu, Yao and Levine, Sergey and Lee, Lisa and Lee, Tsang-Wei Edward and Leal, Isabel and Kuang, Yuheng and Kalashnikov, Dmitry and Julian, Ryan and Joshi, Nikhil J. and Irpan, Alex and Ichter, Brian and Hsu, Jasmine and Herzog, Alexander and Hausman, Karol and Gopalakrishnan, Keerthana and Fu, Chuyuan and Florence, Pete and Finn, Chelsea and Dubey, Kumar Avinava and Driess, Danny and Ding, Tianli and Choromanski, Krzysztof Marcin and Chen, Xi and Chebotar, Yevgen and Carbajal, Justice and Brown, Noah and Brohan, Anthony and Arenas, Montserrat Gonzalez and Han, Kehang},
  booktitle = 	 {Proceedings of The 7th Conference on Robot Learning},
  pages = 	 {2165--2183},
  year = 	 {2023},
  editor = 	 {Tan, Jie and Toussaint, Marc and Darvish, Kourosh},
  volume = 	 {229},
  series = 	 {Proceedings of Machine Learning Research},
  month = 	 {06--09 Nov},
  publisher =    {PMLR},
  url = 	 {https://proceedings.mlr.press/v229/zitkovich23a.html}
}

@inproceedings{ghosh2024octo,
    title={{Octo: An Open-Source Generalist Robot Policy}},
    author = {{Octo Model Team} and Dibya Ghosh and Homer Walke and Karl Pertsch and Kevin Black and Oier Mees and Sudeep Dasari and Joey Hejna and Charles Xu and Jianlan Luo and Tobias Kreiman and {You Liang} Tan and Lawrence Yunliang Chen and Pannag Sanketi and Quan Vuong and Ted Xiao and Dorsa Sadigh and Chelsea Finn and Sergey Levine},
    booktitle = {Proceedings of Robotics: Science and Systems},
    address  = {Delft, Netherlands},
    year = {2024},
  url = {https://octo-models.github.io/}
}

@article{kim2024openvla,
    title={{OpenVLA: An Open-Source Vision-Language-Action Model}},
    author={{Moo Jin} Kim and Karl Pertsch and Siddharth Karamcheti and Ted Xiao and Ashwin Balakrishna and Suraj Nair and Rafael Rafailov and Ethan Foster and Grace Lam and Pannag Sanketi and Quan Vuong and Thomas Kollar and Benjamin Burchfiel and Russ Tedrake and Dorsa Sadigh and Sergey Levine and Percy Liang and Chelsea Finn},
    journal = {arXiv preprint arXiv:2406.09246},
    year={2024},
  url = {https://openvla.github.io/}
}

@InProceedings{shridhar2023peract,
  title = 	 {{Perceiver-Actor: A Multi-Task Transformer for Robotic Manipulation}},
  author =       {Shridhar, Mohit and Manuelli, Lucas and Fox, Dieter},
  booktitle = 	 {Proceedings of The 6th Conference on Robot Learning},
  pages = 	 {785--799},
  year = 	 {2023},
  editor = 	 {Liu, Karen and Kulic, Dana and Ichnowski, Jeff},
  volume = 	 {205},
  series = 	 {Proceedings of Machine Learning Research},
  month = 	 {14--18 Dec},
  publisher =    {PMLR},
  url = 	 {https://proceedings.mlr.press/v205/shridhar23a.html}
}

@InProceedings{goyal2023rvt,
  title = 	 {{RVT: Robotic View Transformer for 3D Object Manipulation}},
  author =       {Goyal, Ankit and Xu, Jie and Guo, Yijie and Blukis, Valts and Chao, Yu-Wei and Fox, Dieter},
  booktitle = 	 {Proceedings of The 7th Conference on Robot Learning},
  pages = 	 {694--710},
  year = 	 {2023},
  editor = 	 {Tan, Jie and Toussaint, Marc and Darvish, Kourosh},
  volume = 	 {229},
  series = 	 {Proceedings of Machine Learning Research},
  month = 	 {06--09 Nov},
  publisher =    {PMLR},
  url = 	 {https://proceedings.mlr.press/v229/goyal23a.html}
}

@InProceedings{gervet2023act3d,
  title = 	 {{Act3D: 3D Feature Field Transformers for Multi-Task Robotic Manipulation}},
  author =       {Gervet, Theophile and Xian, Zhou and Gkanatsios, Nikolaos and Fragkiadaki, Katerina},
  booktitle = 	 {Proceedings of The 7th Conference on Robot Learning},
  pages = 	 {3949--3965},
  year = 	 {2023},
  editor = 	 {Tan, Jie and Toussaint, Marc and Darvish, Kourosh},
  volume = 	 {229},
  series = 	 {Proceedings of Machine Learning Research},
  month = 	 {06--09 Nov},
  publisher =    {PMLR},
  url = 	 {https://proceedings.mlr.press/v229/gervet23a.html}
}

@InProceedings{yuan2025generalflow,
  title = 	 {{General Flow as Foundation Affordance for Scalable Robot Learning}},
  author =       {Yuan, Chengbo and Wen, Chuan and Zhang, Tong and Gao, Yang},
  booktitle = 	 {Proceedings of The 8th Conference on Robot Learning},
  pages = 	 {1541--1566},
  year = 	 {2025},
  editor = 	 {Agrawal, Pulkit and Kroemer, Oliver and Burgard, Wolfram},
  volume = 	 {270},
  series = 	 {Proceedings of Machine Learning Research},
  month = 	 {06--09 Nov},
  publisher =    {PMLR},
  url = 	 {https://proceedings.mlr.press/v270/yuan25a.html}
}

@InProceedings{xu2025im2flow2act,
  title = 	 {{Flow as the Cross-domain Manipulation Interface}},
  author =       {Xu, Mengda and Xu, Zhenjia and Xu, Yinghao and Chi, Cheng and Wetzstein, Gordon and Veloso, Manuela and Song, Shuran},
  booktitle = 	 {Proceedings of The 8th Conference on Robot Learning},
  pages = 	 {2475--2499},
  year = 	 {2025},
  editor = 	 {Agrawal, Pulkit and Kroemer, Oliver and Burgard, Wolfram},
  volume = 	 {270},
  series = 	 {Proceedings of Machine Learning Research},
  month = 	 {06--09 Nov},
  publisher =    {PMLR},
  url = 	 {https://proceedings.mlr.press/v270/xu25a.html}
}

@misc{manuelli2019kpam,
      title={{kPAM: KeyPoint Affordances for Category-Level Robotic Manipulation}},
      author={Lucas Manuelli and Wei Gao and Peter Florence and Russ Tedrake},
      year={2019},
      eprint={1903.06684},
      archivePrefix={arXiv},
      primaryClass={cs.RO},
      url={https://arxiv.org/abs/1903.06684},
}

@inproceedings{gu2024conceptgraphs,
  title={{ConceptGraphs: Open-Vocabulary 3D Scene Graphs for Perception and Planning}},
  author={Qiao Gu and Alihusein Kuwajerwala and Sacha Morin and Krishna Murthy Jatavallabhula and Bipasha Sen and Aditya Agarwal and Corban Rivera and William Paul and Kirsty Ellis and Rama Chellappa and Chuang Gan and Celso Miguel de Melo and Joshua B. Tenenbaum and Antonio Torralba and Florian Shkurti and Liam Paull},
  booktitle={{ConceptGraphs: Open-Vocabulary 3D Scene Graphs for Perception and Planning}},
  pages={5021--5028},
  year={2024},
  organization={IEEE},
  url = {https://concept-graphs.github.io/}
}

@InProceedings{rana2023sayplan,
  title = 	 {{SayPlan: Grounding Large Language Models using 3D Scene Graphs for Scalable Robot Task Planning}},
  author =       {Rana, Krishan and Haviland, Jesse and Garg, Sourav and Abou-Chakra, Jad and Reid, Ian and Suenderhauf, Niko},
  booktitle = 	 {Proceedings of The 7th Conference on Robot Learning},
  pages = 	 {23--72},
  year = 	 {2023},
  editor = 	 {Tan, Jie and Toussaint, Marc and Darvish, Kourosh},
  volume = 	 {229},
  series = 	 {Proceedings of Machine Learning Research},
  month = 	 {06--09 Nov},
  publisher =    {PMLR},
  url = 	 {https://proceedings.mlr.press/v229/rana23a.html}
}

@InProceedings{chang2023ovsg,
  title = 	 {{Context-Aware Entity Grounding with Open-Vocabulary 3D Scene Graphs}},
  author =       {Chang, Haonan and Boyalakuntla, Kowndinya and Lu, Shiyang and Cai, Siwei and Jing, Eric Pu and Keskar, Shreesh and Geng, Shijie and Abbas, Adeeb and Zhou, Lifeng and Bekris, Kostas and Boularias, Abdeslam},
  booktitle = 	 {Proceedings of The 7th Conference on Robot Learning},
  pages = 	 {1950--1974},
  year = 	 {2023},
  editor = 	 {Tan, Jie and Toussaint, Marc and Darvish, Kourosh},
  volume = 	 {229},
  series = 	 {Proceedings of Machine Learning Research},
  month = 	 {06--09 Nov},
  publisher =    {PMLR},
  url = 	 {https://proceedings.mlr.press/v229/chang23b.html}
}

@InProceedings{haldar2025pointpolicy,
  title = 	 {{Point Policy: Unifying Observations and Actions with Key Points for Robot Manipulation}},
  author =       {Haldar, Siddhant and Pinto, Lerrel},
  booktitle = 	 {Proceedings of The 9th Conference on Robot Learning},
  pages = 	 {1825--1846},
  year = 	 {2025},
  editor = 	 {Lim, Joseph and Song, Shuran and Park, Hae-Won},
  volume = 	 {305},
  series = 	 {Proceedings of Machine Learning Research},
  month = 	 {27--30 Sep},
  publisher =    {PMLR},
  url = 	 {https://proceedings.mlr.press/v305/haldar25a.html}
}

@inproceedings{haldar2024baku,
 author = {Haldar, Siddhant and Peng, Zhuoran and Pinto, Lerrel},
 booktitle = {Advances in Neural Information Processing Systems},
 doi = {10.52202/079017-4484},
 editor = {A. Globerson and L. Mackey and D. Belgrave and A. Fan and U. Paquet and J. Tomczak and C. Zhang},
 pages = {141208--141239},
 publisher = {Curran Associates, Inc.},
 title = {{BAKU: An Efficient Transformer for Multi-Task Policy Learning}},
 url = {https://proceedings.neurips.cc/paper_files/paper/2024/file/ff887781480973bd3cb6026feb378d1e-Paper-Conference.pdf},
 volume = {37},
 year = {2024}
}

@article{eze2026unveiler,
  title = {{Learning Object-Centric Spatial Reasoning for Sequential Manipulation in Cluttered Environments}},
  author = {Eze, Chrisantus and Julian, Ryan C. and Crick, Christopher},
  journal = {arXiv preprint arXiv:2603.02511},
  year = {2026},
  url = {https://arxiv.org/abs/2603.02511}
}

@inproceedings{kumar2024tats,
  title={Trajectory-aligned space-time tokens for few-shot action recognition},
  author={Kumar, Pulkit and Padmanabhan, Namitha and Luo, Luke and Rambhatla, Sai Saketh and Shrivastava, Abhinav},
  booktitle={European Conference on Computer Vision},
  pages={474--493},
  year={2024},
  organization={Springer}
}

@inproceedings{kumar2025trokens,
  title={Trokens: Semantic-Aware Relational Trajectory Tokens for Few-Shot Action Recognition},
  author={Kumar, Pulkit and Huang, Shuaiyi and Walmer, Matthew and Rambhatla, Sai Saketh and Shrivastava, Abhinav},
  booktitle={2025 IEEE/CVF International Conference on Computer Vision (ICCV)},
  pages={13544--13556},
  year={2025},
  organization={IEEE}
}

@inproceedings{vidparse,
  title={{VidParse}: Online Parsing of Egocentric Procedures Like a Pro},
  author={Gupta, Anubhav and Kambhamettu, Archit and Agarwal, Vatsal and Kumar, Pulkit and Shrivastava, Abhinav},
  booktitle={European Conference on Computer Vision},
  pages={552--570},
  year={2026},
  organization={Springer}
}

@inproceedings{memstream,
  title={Going down memory lane: Scaling tokens for video stream understanding with dynamic {KV-Cache} memory},
  author={Agarwal, Vatsal and Suri, Saksham and Gwilliam, Matthew and Kumar, Pulkit and Shrivastava, Abhinav},
  booktitle={The Fortieth Annual Conference on Neural Information Processing Systems},
  year={2026}
}

@inproceedings{huang2025trend,
  title={{TREND}: Tri-teaching for robust preference-based reinforcement learning with demonstrations},
  author={Huang, Shuaiyi and Levy, Mara and Gupta, Anubhav and Ekpo, Daniel and Zheng, Ruijie and Shrivastava, Abhinav},
  booktitle={2025 IEEE International Conference on Robotics and Automation (ICRA)},
  pages={9574--9581},
  year={2025},
  organization={IEEE}
}
}

\clearpage
\edef\arxivappendixpage{\number\value{page}}
\renewcommand{\maketitlesupplementary}{%
    \setcounter{page}{\arxivappendixpage}%
    \twocolumn[{%
        \pdfbookmark[0]{Appendix}{appendix}%
        \centering\Large\bfseries Appendix\par
        \vspace{1em}%
    }]%
}
\setcounter{dbltopnumber}{3}
\renewcommand{\dbltopfraction}{0.90}
\renewcommand{\textfraction}{0.08}
\clearpage
\setcounter{page}{1}
\maketitlesupplementary

\appendix
\section{Implementation Details}
\label{supp:implementation}

At each replan, Relate2Act uses five frames of object points and robot state to select the active command and its source and destination. Here we describe how the observations and training labels are constructed, then follow those selections through the encoder and action decoder to the actions executed by the robot.

\subsection{Object Observations}
\label{supp:observations}

\paragraph{Detection and tracking.}
We use SAM3~\cite{carion2025sam3segmentconcepts} to segment objects in the initial RGB frame and Track-On2~\cite{aydemir2025trackon2} to follow their image points, providing 20 points per object to the policy. In the real-world pipeline, we erode each mask to approximately 60\% of its original area and sample its centroid and 19 points spaced uniformly along the eroded contour. Contour samples with invalid depth are replaced by farthest-point samples from the mask interior. The simulation pipeline uses farthest-point sampling of the lifted mask pixels. Each object retains the same index across frames, and each point trajectory follows the image location initialized for that point. This correspondence lets the encoder associate changes in the point set with the motion of a particular object.

For an image point $(u,v)$ with depth $D_t(u,v)$, we compute its position in the robot base frame as
\begin{equation}
 p_t=R_t\!\left(D_t(u,v)K^{-1}[u,v,1]^\top\right)+T_t,
\end{equation}
where $K$ is the camera intrinsic matrix and $(R_t,T_t)$ is the calibrated transform from the camera to the robot base frame. For a moving robot base, we first maintain tracks in world coordinates and then transform them into the current base frame.

\paragraph{Occlusion handling.}
We lift visible tracks using valid depth and estimate each object's rigid motion from its initial point set to its visible current points. We apply the estimated transform to the initial points and refit it after discarding visible correspondences whose predicted and observed 3D positions differ by more than 2\,cm. Occluded points and tracks inconsistent with this transform are replaced by the rigid prediction. A fit requires at least four visible points. When a fit is unavailable, missing points retain their previous positions. This procedure maintains a fixed-size point set through partial occlusions.

\paragraph{Histories and normalization.}
The relationship encoder and action decoder receive the current observation and the four preceding observations ($H=4$). At the start of a trajectory, we repeat its first observation to fill the history. We standardize point coordinates and robot-state channels using statistics fitted on the training split, which are stored with each checkpoint and reused at evaluation. The 15-dimensional robot-state layout contains the end-effector position and rotation vector, two finger positions, six arm-joint positions, and one padding channel. The frozen encoder retains its own normalization when the decoder uses separately fitted state statistics.

The real robot records its end-effector pose and joint positions more frequently than the camera records images. We use the front RGB timestamps as the time reference, pairing each RGB frame with the nearest depth frame within 40\,ms and interpolating the robot pose and joint positions to the image timestamp. For the binary gripper state, we use the most recent recorded value. We then resample each demonstration at 10\,Hz, pairing the nearest synchronized image with the robot state at each sampling time. We trim idle time at the start and end of each demonstration and shorten long pauses between movements. When trimming a pause, we leave the frames immediately before and after each gripper closure or opening intact because these transitions mark grasps and releases. The recorded binary gripper signal is converted into open and closed finger-position values in the demonstration state layout. Within each observation setting, all policies use the same prepared demonstrations and split.

\paragraph{Simulation inputs.}
The tracked-point settings use calibrated RGB-D renders. At the initial frame, we use simulator geometry to associate detections with named object instances, using surface samples projected into the image to match missed instances. Subsequent observations of tracked objects come from their image tracks and depth measurements. RoboCasa-Atomic retains simulator geometry for fixtures and articulated parts. LIBERO-10 retains simulator geometry for slots that require it in at least half of a task's training demonstrations. These choices are applied consistently to the methods within each comparison. The simulator-point settings replace visual tracks with sampled simulator geometry. In simulation, the demonstrations record the active command index and the identities of its source and destination objects. These annotations supervise the encoder during training. At inference, the encoder predicts all three from the command list, object tracks or simulator points, and robot state. We describe the supervision for relation status in Section~\ref{supp:supervision}.

\subsection{Recovering Relationship Supervision}
\label{supp:supervision}

The real-world demonstrations provide the command sequence, robot observations, and object tracks from which we recover active-command and object-role labels. Although offline recovery uses the complete demonstration, policy inputs during training and execution remain causal observation windows.

\paragraph{Tracks used for label recovery.}
Noise in the point tracks can make a resting object appear to move. To recover supervision labels, we assume that the objects are rigid and that only the robot moves them. We use this assumption to correct the tracks offline so that points on resting objects stay fixed in the world frame, while points on a carried object follow the gripper. The policy receives the original tracked observations during training and inference.

\paragraph{Command intervals and source labels.}
We match each gripper closure and subsequent release to a command in demonstration order. To identify the source object for that command, we look for the object that moves with the gripper. We measure each object's tracked centroid and the gripper position in the robot base frame, then compare how consistently their offset is maintained during the grasp. Starting 0.25 s after closure and continuing through release, we consider objects whose centroids move more than 2 cm and select the one whose centroid-to-gripper offset varies least over that interval. If no object moves that far, we select the one with the largest displacement. After release, the active command advances when the gripper first moves horizontally by 5 mm from the release position, or at the next closure if that movement does not occur.

\paragraph{Destination labels.}
To identify the destination, we compare the released source with every other tracked object in the scene. We evaluate their geometry 0.5 s after release, using the last frame if the demonstration ends sooner. For an in or on placement, we first ask which objects lie beneath the source when viewed from above. The source centroid must fall inside the horizontal convex hull of the candidate's points, allowing a 1 cm margin. We then compare their heights. A candidate can contain the source if its bottom lies at or below the bottom of the source, allowing 1 cm of measurement error. For a candidate to support the source, its \textbf{top} must satisfy that same height test.

For an on or in placement, several objects in a stack may lie beneath the source. For example the orange may be in a bowl, which is in turn on a plate. To identify which object the source was placed on or in, we select the uppermost layer that satisfies the placement criteria. Among objects that pass the containment or support test, we retain those whose horizontal bounding-box area is at least one quarter that of the largest containment candidate, then choose the one with the highest top surface. If no candidate passes the containment test and the command specifies a nondirectional placement, we choose the highest supporting object when available.

For a directional command such as \emph{place the banana left of the plate}, we use the side named in the command when containment has not identified a destination. We consider objects to the right of the released banana and choose the one that minimizes the distance between their nearest tracked points plus the absolute separation of their centroids along the front--back axis. For front--back commands, the alignment term instead measures left--right separation. If these rules yield no candidate, we minimize the nearest-point distance plus the smaller of the two horizontal centroid separations across all candidates.

Several commands can refer to the same destination. In \emph{set breakfast}, placing the apple on the plate identifies the plate directly from contact geometry, whereas placing the banana to its left can leave several objects on the correct side. We use the plate identified from the apple placement to label the destination of the banana command as well. More generally, for commands with the same destination description, we use the object identified most often by the containment or support tests, provided it differs from that command's source.

\paragraph{Relation-status targets.}
The predicate head learns whether each commanded relation holds at the sampled frame. For directional relations, we use the minimum and maximum coordinates of each object's points to determine how far it extends along each horizontal axis. For \emph{left of}, for example, the rightmost source point must lie to the left of the leftmost destination point, allowing up to 2.5 cm of overlap, and the objects' front-to-back ranges must overlap. We apply the same test along the corresponding axes for the other directions. For \emph{in} and \emph{on}, we test whether the source centroid lies within the destination's horizontal bounding box dilated by 1 cm, and whether the destination's lowest point is no more than 1 cm above the source's lowest point. For articulated relations without a geometric predicate, the target indicates whether the recorded command index has advanced past that command. In the real-world demonstrations, directional words follow the perspective of a person standing beside the robot and facing the front camera, so \emph{left} corresponds to positive $x$ in the robot base frame and \emph{in front of} to negative $y$.

\subsection{Relationship Encoder}
\label{supp:encoder}

\paragraph{Object and robot-state tokens.}
The relationship encoder builds one token for each object's five-frame point history and one for the robot-state history. To encode the geometry of object $i$ in a single frame, we subtract its centroid from each point and pass the centered coordinates through a shared point MLP ($3\rightarrow128\rightarrow128$). We take the mean and maximum of the point features and concatenate both with the centroid, preserving the object's position in the robot base frame. A frame-level MLP ($259\rightarrow128\rightarrow128$) maps this vector to a 128-dimensional feature. We concatenate the five frame features in temporal order and use a history MLP ($640\rightarrow128\rightarrow128$) to produce the object token. A separate robot-state MLP ($75\rightarrow128\rightarrow128$) maps the five 15-dimensional robot states to a token of the same width. The hidden layers use LayerNorm and GELU. The point MLP uses no dropout, and the remaining encoder MLPs use dropout 0.1.

\paragraph{Command tokens.}
We embed source and destination descriptions with the frozen \texttt{all-MiniLM-L6-v2} Sentence-BERT model~\cite{reimers-gurevych-2019-sentence}. We concatenate the resulting 384-dimensional unit-norm embeddings with a one-hot relation vector, project them through an MLP with hidden and output widths of 128, then add a learned command-position embedding. Tasks have at most eight command slots. Unused slots are zero padded. When a command identifies the source by its location relative to another object, the token also encodes that identifying relation and the names of up to two reference objects. This lets the encoder distinguish, for example, which of several bowls the robot should move before selecting where to place it. Commands without a spatial descriptor use the designated null descriptor and zero anchor embeddings.

\paragraph{Attention and prediction heads.}
The transformer in the relationship encoder attends jointly to the object, robot-state, and command tokens together with a learned summary token. It has two pre-normalized layers with four attention heads, feature width 128, feed-forward width 512, GELU activations, and dropout 0.1. A final LayerNorm produces the command features $h_{t,j}^{\mathrm{cmd}}$, object features $h_{t,i}^{\mathrm{obj}}$, and summary feature $h_t^{\mathrm{sum}}$. During training, we randomly permute the object histories and update the source and destination indices to match. Padding masks exclude absent objects and commands from attention and selection.

The predicate head $F_{\mathrm{pred}}$ combines each command feature with the summary feature to estimate whether its relation holds. We detach the resulting logit before applying the learned projection $E$ ($1\rightarrow128$) and adding it to the command feature. A transformer layer mixes the updated command features, and the command head $F_{\mathrm{cmd}}$ combines each resulting feature with the scene summary to produce one logit per command. Both the predicate head and the command head use a $256\rightarrow128\rightarrow1$ MLP.

During encoder training, we use the ground-truth active command to train the source and destination heads. During decoder training and inference, we take the argmax over the frozen encoder's command logits to obtain the active command index $k_t$. In both cases, we retrieve the chosen command's original feature, from before the relation-status update, and add its learned projection to the scene summary to form the object-selection query $q_t$. For each object $i$, we concatenate $q_t$ with its feature $h_{t,i}^{\mathrm{obj}}$ and pass the result to two separate $256\rightarrow128\rightarrow1$ MLPs. One produces a source logit for each object and the other produces a destination logit. Taking the argmax over objects for each head independently gives the predicted source index $s_t$ and destination index $d_t$.

\paragraph{Sampling and optimization.}
Encoder training uses every tenth demonstration frame, together with recorded decision frames and frames within five steps of a command transition. Tasks with more or longer demonstrations can contribute more training frames. To give each task equal sampling weight, we weight each eligible frame by the inverse of the number of eligible frames from its task. We train all four heads together for 100 epochs using AdamW, batch size 128, learning rate $3\times10^{-4}$, and weight decay $10^{-4}$. The source and destination cross-entropies each have unit weight, and the predicate loss has weight $\lambda_{\mathrm{pred}}=0.5$.

To give the predicate head more examples of spatial relations in the same scene, we sample two to four additional source--relation--destination triples as auxiliary training examples, up to the number of free command slots. For each triple, we draw two distinct scene objects and a relation, then use their observed geometry to label whether that relation holds at the sampled frame. The additional tokens participate in attention and contribute to the predicate loss, which averages binary cross-entropy over all valid relation-status targets. Only the commands in the demonstrated task are eligible for active-command selection. During decoder training, we use the final encoder checkpoint with fixed weights and dropout disabled.

\subsection{Action Decoder}
\label{supp:decoder}

\paragraph{Conditioning and architecture.}
At each training frame, the frozen encoder predicts the active command and its source and destination objects, which we use to gather their centroid and axis-aligned extent histories and construct the context $g_t$ defined in the main text. The decoder receives the selected relation one-hot vector rather than the command's position in the command sequence. Two successive projection MLPs, each with hidden width 256 and output width 128, produce the conditioning vector $z_t$. Their hidden layers use LayerNorm and GELU without dropout. The decoder does not receive the encoder's continuous summary feature.

The temporal U-Net from Diffusion Policy~\cite{chi2023diffusion} uses channel widths $(64,128,256)$, convolution kernel size 5, and eight GroupNorm groups. At each denoising step, the decoder receives the noisy action chunk, the diffusion index $n$ identifying its noise level, and the conditioning vector $z_t$ encoding the selected geometry, robot-state history, and requested relation. We encode $n$ as a 128-dimensional diffusion-step embedding and concatenate it with $z_t$. In each residual block, a learned projection maps this concatenated vector to one scale and one bias per output channel. These FiLM parameters~\cite{perez2018film} scale and shift the output of the first convolutional block, then the second convolutional block processes the modulated features, and its output is added to the skip connection.

\paragraph{Action chunks and denoising objective.}
At frame $t$, the training target is the next 16 consecutive actions. If the demonstration ends before the chunk is complete, we fill the remaining positions with the final recorded action. We use a shared 13-channel action layout. On the real robot, each action specifies a Cartesian change in gripper position and orientation in the robot base frame, together with an open or close command. In simulation, actions follow the benchmark's joint-delta or operational-space controller. We normalize the action targets to $[-1,1]$ using the training split.

During training, we start with a normalized demonstration chunk $\widetilde A_t$ and teach the U-Net to estimate the noise added to it. We sample a diffusion index $n$ uniformly from the 100-step squared-cosine schedule and draw a noise array $\epsilon$ of the same shape as the action chunk, with independent standard Gaussian entries. The noisy training input is
\begin{equation}
\widetilde A_t^{n}=\sqrt{\bar\alpha_n}\,\widetilde A_t+\sqrt{1-\bar\alpha_n}\,\epsilon,
\end{equation}
where $\bar\alpha_n$ sets the fraction of signal retained at diffusion index $n$. Given the noisy chunk, the embedding of $n$, and the relationship conditioning $z_t$, the U-Net estimates the noise at each action position. The action loss $\mathcal L_{\mathrm{act}}$ measures the mean squared error between this estimate and the sampled noise across the 16-action chunk.

\paragraph{Optimization.}
We sample tasks uniformly and frames uniformly within each task. Decoder training uses AdamW with batch size 64, weight decay $10^{-6}$, gradient-norm clipping at 1, and Gaussian noise of standard deviation 0.01 on normalized robot-state inputs. The learning rate starts at $10^{-4}$ and follows cosine decay to 5\% of that value. We maintain an exponential moving average of decoder weights with power 0.75 and evaluate the final checkpoint's averaged weights. The training budgets are 150k updates for the real-world tasks, 60k for each LIBERO suite, and 300k for RoboCasa-Atomic and RoboCasa-Relations.

\subsection{Execution}
\label{supp:execution}

At each replan, the relationship encoder uses the latest five observations and the command list to predict the relation state $r_t=(k_t,s_t,d_t)$, which identifies the active command, its source object, and its destination object. We use the source and destination indices to retrieve the two objects' centroid and extent histories from the object-point observations, and the command index to retrieve the requested relation. Together with the robot-state history, these inputs condition the decoder which generates a 16-action chunk in 20 DDPM denoising steps. The robot executes the first eight actions, then the encoder updates the relation state from the latest observations. This allows the next chunk to direct the gripper toward a new source or destination as the task advances. Each benchmark uses its native controller. On the real robot, each Cartesian increment is applied relative to the measured gripper pose, and the rollout limits are 650, 750, and 850 control ticks for tasks with one, two, and three subtasks, respectively.

\section{RoboCasa-Relations Benchmark}
\label{supp:robocasa_relations}

\begin{figure*}[t]
    \centering
    \includegraphics[width=\textwidth]{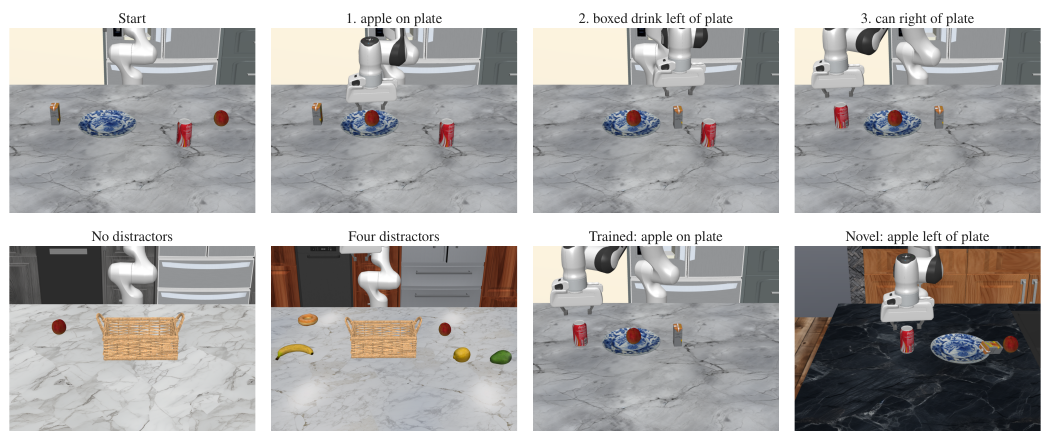}
    \caption{\textbf{RoboCasa-Relations demonstrations.} The top row follows a single task through three placements around the same plate. The bottom row shows how distractors change the scene for apple in basket, then compares the trained apple-on-plate command with the withheld apple-left-of-plate command. The front camera faces the robot, so the robot's left appears on the right of each image.}
    \label{fig:supp_relations_overview}
\end{figure*}

RoboCasa-Relations evaluates whether a policy can track which placement comes next as successive manipulations change the scene. Each command names the object to move, the spatial relation to establish, and the destination object that serves as the reference. For example, in the place-setting demonstration in Figure~\ref{fig:supp_relations_overview}, the robot places an apple on a plate, a boxed drink to the left of the plate, and a can to its right. The plate remains the destination throughout, but the policy must recognize when each placement is complete to select the next source. Other tasks move the same source more than once, so identifying the object to grasp can still leave the next placement ambiguous.

\begin{table}[t]
    \centering
    \caption{\textbf{RoboCasa-Relations at a glance.} Trial counts are per training seed.}
    \label{tab:supp_relations_summary}
    \small
    \setlength{\tabcolsep}{4pt}
    \renewcommand{\arraystretch}{1.08}
    \begin{tabular*}{\linewidth}{@{\extracolsep{\fill}}ll@{}}
\toprule
Property & Value \\
\midrule
Robot & Franka Panda on an Omron mobile base \\
Control & 20\,Hz joint-position deltas, binary gripper \\
Base tasks & 55 in 23 families \\
Subtasks per task & 1 to 4 (27 / 15 / 12 / 1 tasks) \\
Relations & in, on, left of, right of, in front of, behind \\
Object categories & 45 (20 sources, 13 destinations) \\
Distractors per scene & 0, 2, or 4 \\
Training kitchens & 7 layouts, 50 styles \\
Train / val. (sim.) & 3,350 / 671 \\
Train / val. (tracked) & 3,245 / 646 \\
Demonstration length & 184 to 2,137 control steps \\
Trained-task trials & 549 \\
Held-out orders & 41 orders of 15 tasks, 406 trials \\
Novel combinations & 16 tests, 160 trials \\
Step budget & 3,200 control steps (160\,s) \\
\bottomrule
    \end{tabular*}
\end{table}

We construct the tasks in RoboCasa kitchens~\cite{robocasa2024}, where a Franka Panda arm on an Omron mobile base manipulates objects on a kitchen island. Table~\ref{tab:supp_relations_tasks} lists the ordered commands for 23 task families. A family specifies what the robot must do, and its variants change how many additional objects are present while keeping those commands fixed. For example, the apple-in-basket variants in Figure~\ref{fig:supp_relations_overview} ask for the same placement with either an uncluttered workspace or several other objects beside the basket. Thirteen families have variants with zero, two, or four distractors, six have variants with zero or two, and four have a single version. Together they form 55 base tasks, of which 27 have one subtask, 15 have two, 12 have three, and one has four. Across the 97 command occurrences in these tasks, the requested relations are \emph{in} (30), \emph{on} (28), \emph{right of} (12), \emph{left of} (9), \emph{in front of} (9), and \emph{behind} (9).

The scenes contain 45 object categories. Twenty serve as sources, 13 serve as destinations, and 12 appear only as distractors. An object used as a source or destination in one task can also appear as a distractor in another, so the command list determines which objects matter in a given scene. Of the 28 tasks with multiple subtasks, 25 include commands sharing a destination, and three task families require moving the same object more than once. In one such family, the robot first places a can on a scale and then moves it to the right of the scale. Completing the second command deliberately undoes the first spatial relation, which makes the order of the placements essential to scoring the task.

To give directional commands a consistent meaning across kitchens, we interpret them in the robot base frame at the first control step. The forward axis points from the robot across the island, and the lateral axis points to the robot's left. For \emph{left of}, the checker compares the rightmost extent of the source with the leftmost extent of the destination, allowing 2.5\,cm of overlap along that axis and requiring their front-to-back ranges to overlap. The other directional relations use the corresponding axes and directions. For \emph{in} and \emph{on}, the checker uses RoboCasa's receptacle test to determine whether the source has been placed in or on the named destination. These checks define the benchmark annotations and rollout scoring. Section~\ref{supp:supervision} describes how we obtain the encoder's training targets from object points.

We generate scenes on islands at least 2.4\,m long and 1.4\,m wide, with objects placed 0.38--0.79\,m in front of the robot base and within 0.5\,m to either side. The arm starts in the same configuration at the near edge of this region. If a directional command already holds at initialization, we resample the scene so that the requested placement requires moving the source.

To collect demonstrations, a scripted planner executes the commands in order. For each command, it localizes the objects using depth images from three cameras and uses OMPL motion planning and collision-aware inverse kinematics to approach the source, grasp and lift it, move it to the requested location, release it, and retreat. For directional placements, the planner uses the sizes of both objects and a default clearance of 4\,cm to choose a target position. The robot acts at 20\,Hz through joint-position increments of at most 0.05\,rad per step and a binary gripper command. We accept a demonstration only when the benchmark checker confirms the requested relation at the end of every command, retrying unsuccessful scenes with a new seed. Each demonstration stores the simulator state and camera calibration so that its observations can be reconstructed from the same trajectory.

The training set extends the base tasks with demonstrations that either execute familiar commands in new orders or change the requested spatial relation while keeping the source and destination objects fixed. Each base task contributes approximately 50 training demonstrations and ten validation demonstrations. Of the 3,350 training demonstrations, 2,723 cover the base tasks, 544 cover eleven alternative orders across five multi-subtask families, and 83 cover two variants that change where the source objects must be placed relative to the same destination. Table~\ref{tab:supp_relations_summary} gives the prepared training and validation counts for both observation settings.

The three evaluation splits vary different parts of the task. \textbf{Trained tasks} keep the demonstrated commands and their order while changing the initial object placements. Training kitchens draw from seven layouts and 50 styles, and trained-task evaluation draws new placements from the same pools. \textbf{Held-out orders} use the trained-task evaluation scenes and permute familiar commands into sequences absent from all demonstrations, including the demonstrated order variants. This gives 41 held-out orders across 15 base tasks.

\textbf{Novel combinations}, on the other hand, change the requested placement itself. We replace one demonstrated command with a source--relation--destination triple absent from training, while each element of the triple is familiar. For example, one test changes \emph{apple on plate} to \emph{apple left of plate} and retains the remaining place-setting commands. Table~\ref{tab:supp_relations_composition} lists all 16 replacements and their positions in the sequence. The replacements cover four \emph{on}, three \emph{in}, four \emph{right of}, three \emph{left of}, one \emph{behind}, and one \emph{in front of} command. Five appear first and eleven occur after at least one familiar command. Each replacement is evaluated in ten scenes drawn from training layouts and styles, without distractors.

To measure sequential execution, we start each trial from its stored initial state and check the active command after every control step. The checker advances only after the robot grasps the named source, opens the gripper and releases it, and the released object satisfies the requested relation. Once the checker marks a command as complete, it remains complete even if a later placement changes the relation, as in the can-and-scale task. Full-task success requires completing every command in order within 3,200 control steps (160\,s). Novel-command completion uses the same ordered checker and counts success as soon as the withheld command is completed. If that command occurs second, the robot must complete both the first and second placements, and any subsequent failure affects only full-task success.

\begin{table*}[t]
    \centering
    \caption{\textbf{RoboCasa-Relations base tasks.} Each family lists its ordered commands as source, relation, and destination. Variants E, M, and H add zero, two, and four distractor objects, and single-variant families have no distractors. The 23 families form 55 base tasks.}
    \label{tab:supp_relations_tasks}
    \small
    \setlength{\tabcolsep}{4pt}
    \renewcommand{\arraystretch}{1.05}
    \begin{tabular}{@{}clll@{}}
\toprule
Subtasks & Family & Commands & Variants \\
\midrule
1 & Apple in basket & apple in basket & E, M, H \\
1 & Boxed drink in front of cup & boxed drink in front of cup & E, M \\
1 & Boxed drink on scale & boxed drink on digital scale & E, M, H \\
1 & Can behind cup & can behind cup & E, M \\
1 & Can in front of mug & can in front of mug & E, M \\
1 & Ketchup behind mug & ketchup behind mug & E, M \\
1 & Mango on plate & mango on plate & E, M, H \\
1 & Milk behind glass cup & milk behind glass cup & E, M \\
1 & Mustard behind teapot & mustard behind teapot & E, M, H \\
1 & Mustard in front of teapot & mustard in front of teapot & E, M \\
1 & Potato in pot & potato in pot & E, M, H \\
\midrule
2 & Weigh can and move right & can on digital scale, can right of digital scale & E, M, H \\
2 & Drink and can around jug & boxed drink in front of jug, can right of jug & E, M, H \\
2 & Ketchup on scale, onion in pot & ketchup on digital scale, onion in pot & E, M, H \\
2 & Lemon and corn in pot & lemon in pot, corn in pot & E, M, H \\
2 & Potatoes on cutting board & potato on cutting board, sweet potato on cutting board & E, M, H \\
\midrule
3 & Apple place setting & apple on plate, boxed drink left of plate, can right of plate & single \\
3 & Cooking preparation & potato in pot, corn left of pot, lemon right of pot & single \\
3 & Fruit in bowl & avocado in bowl, peach in bowl, pear in bowl & E, M, H \\
3 & Weigh milk, then condiment & milk on digital scale, milk left of digital scale, condiment bottle on digital scale & E, M, H \\
3 & Pantry around tupperware & canned food in tupperware, jam left of tupperware, jar right of tupperware & E, M, H \\
3 & Unpack groceries & can on tray, mustard left of tray, ketchup right of tray & single \\
\midrule
4 & Weigh and store citrus & lemon on digital scale, lemon in bowl, orange on digital scale, orange in bowl & single \\
\bottomrule
    \end{tabular}
\end{table*}

\begin{table}[t]
    \centering
    \caption{\textbf{Novel-combination tests.} Each test replaces one command of a training task with an untrained source--relation--destination triple. Position gives the novel command's place in the command list.}
    \label{tab:supp_relations_composition}
    \small
    \setlength{\tabcolsep}{3pt}
    \renewcommand{\arraystretch}{1.05}
    \begin{tabular*}{\linewidth}{@{\extracolsep{\fill}}llc@{}}
\toprule
Training task & Novel command & Position \\
\midrule
Apple place setting & boxed drink behind plate & 2 \\
Apple place setting & can in front of plate & 3 \\
Apple place setting & apple left of plate & 1 \\
Apple place setting & boxed drink right of plate & 2 \\
Apple place setting & boxed drink on plate & 2 \\
Apple place setting & can on plate & 3 \\
Cooking preparation & lemon left of pot & 3 \\
Cooking preparation & corn right of pot & 2 \\
Weigh can and move right & can left of digital scale & 2 \\
Drink and can around jug & boxed drink right of jug & 2 \\
Potatoes on cutting board & potato right of cutting board & 1 \\
Potatoes on cutting board & can on cutting board & 2 \\
Mango on plate & potato on plate & 1 \\
Lemon and corn in pot & can in pot & 1 \\
Fruit in bowl & apple in bowl & 1 \\
Fruit in bowl & corn in bowl & 2 \\
\bottomrule
    \end{tabular*}
\end{table}

\section{Evaluation Protocols and Baseline Training}
\label{supp:benchmark_protocols}

Within each shared-point comparison, the policies train on the same demonstrations and receive the same task instructions, object points, and robot state. We evaluate the final training checkpoint for each method. In simulation, we also match the initial scene and the random seed for each trial across methods, so the policies attempt the same tasks from the same object arrangements. The following protocols specify how we construct the observations and measure success in each environment.

\subsection{Real-World Tasks}
\label{supp:real_world_protocol}

We evaluate whether a policy can continue manipulating the correct objects as a physical task progresses. The ten tasks range from individual placements to sequences in which several objects share a destination or an object changes roles between commands. Four tasks contain one subtask, three contain two, and three contain three. A UR5e arm with a Robotiq gripper executes each task using an external RealSense RGB-D camera for visual input. Relate2Act, ACT, Diffusion Policy (DP), DP3, and MT-ACT observe object points tracked from this camera as described in Section~\ref{supp:observations}. For 3D Diffuser Actor (3DDA), we supply calibrated RGB-D images from the same camera so its native visual encoder can use its pretrained CLIP features.

Each method trains on 300 demonstrations for 150k policy updates, with 54 additional demonstrations reserved for validation. We evaluate ten initial configurations per task, yielding 100 trials per method. A trial succeeds when the robot completes the requested task within its control budget. We allow 650, 750, and 850 control steps for tasks with one, two, and three subtasks, respectively. Since every task has ten trials, each task contributes equally to the overall success rate.

To test whether additional objects interfere with a familiar placement, we keep the cup-on-plate command fixed and add one, two, or three objects to the scene. The orange, bowl, and apple appear in demonstrations of other tasks, are visually distinct from the target cup, and never appear in the cup-on-plate demonstrations. We evaluate Relate2Act, ACT, MT-ACT, and 3DDA on ten layouts for each number of added objects, giving 30 added-object trials per method. For the zero-added-object condition, we use the ten cup-on-plate trials from the main evaluation.

\subsection{RoboCasa-Relations}
\label{supp:relations_protocol}

We use the three splits defined in Section~\ref{supp:robocasa_relations} to evaluate trained tasks, held-out command orders, and novel object--relation combinations. In the tracked-point setting, we identify the objects in the first front-camera RGB-D image with the aid of simulator geometry, which associates each detection with a named object instance. Track-On2~\cite{aydemir2025trackon2} then follows the object points in the image, and the calibrated depth measurements give their positions in the robot base frame. In the simulator-point setting, the simulator supplies each object's surface points directly.

Policies train for 300k updates in the main comparison. For each training seed, the evaluation contains 549 trained-task trials, 406 held-out-order trials, and 160 novel-combination trials. We use the scheduled trial count as the denominator for each reported split, counting missing trials and initialization failures as failures. We report mean success across three training seeds with tracked points and five with simulator points. For the trained-task breakdown by length, we group trials by the number of requested subtasks and pool outcomes across seeds within each group. Each seed contributes 270 one-subtask, 150 two-subtask, 119 three-subtask, and ten four-subtask trials. The decoder and training ablations use five simulator-point seeds.

\subsection{RoboCasa-Atomic}
\label{supp:atomic_protocol}

RoboCasa-Atomic~\cite{robocasa2024} evaluates individual manipulation skills, including moving objects between locations and operating articulated parts such as doors and drawers. In the tracked-point setting, the camera moves with the robot base, so we maintain the movable-object tracks in world coordinates and express them in the current robot base frame when constructing each policy observation. We use calibrated RGB-D images to track movable objects and simulator geometry to represent fixtures and their articulated parts during both training and evaluation. If the detector misses a required movable object at initialization, the trial counts as a failure. We also evaluate a simulator-point setting that supplies geometry for the movable objects as well as the fixtures.

The training data cover 25 atomic tasks, including navigation, with 1,125 prepared demonstrations for tracked points and 1,232 for simulator points. Each policy trains for 300k updates. We measure manipulation success on the 24 manipulation tasks, running ten trials in each of five fixed scenes per task, for 1,200 trials per training seed. Table~\ref{tab:supp_atomic} reports the mean and sample standard deviation across three seeds.

\subsection{LIBERO}
\label{supp:libero_protocol}

LIBERO-Spatial~\cite{liu2023libero} tests whether the policy can identify an object from its location relative to other objects. When several identical bowls are present, for example, the source description specifies which bowl to move by naming its relation to a reference object. We preserve that description in the task instruction. LIBERO-10 tests whether the policy can continue through successive manipulations, with nine two-subtask tasks and one single-subtask task. For each method, we train one policy on all ten LIBERO-Spatial tasks and a separate policy on all ten LIBERO-10 tasks.

In the tracked-point setting, we use simulator geometry at the first frame to associate object instances with detections from the calibrated agent-view RGB-D camera. LIBERO-10 also uses simulator geometry for specified objects throughout execution. We determine these from the training demonstrations for each task, retaining simulator geometry at evaluation for any object slot that uses it in at least half of those demonstrations. Both suites use LIBERO's operational-space controller, which converts the requested change in end-effector pose into arm motion and applies the gripper command. After 60k training updates, we evaluate each policy from all 50 stored initial states per task, giving 500 episodes per suite per training seed. Table~\ref{tab:supp_libero} reports the mean and sample standard deviation across five seeds.

\subsection{Baseline Observations and Training}
\label{supp:baseline_training}

\paragraph{Object observations and task instructions.}
To compare how policies use the same scene information, we adapt the baseline observation encoders to the shared object points while preserving their action models. ACT and DP encode each object's points with a PointNet-style network, combine the observations over time, and pool across objects to obtain a scene feature. MT-ACT also encodes object points, while BAKU conditions its point encoder on the task instruction. DP3 receives the union of all objects' points as a single point cloud. In simulation, 3DDA receives the same 20 points per object in metric coordinates in place of its RGB-D visual features. These methods have access to the points of every object. Relate2Act's encoder likewise receives all objects, then selects the source and destination whose geometry conditions its action decoder.

On RoboCasa-Relations, every method receives the same command tokens in the same task order. Each token combines Sentence-BERT embeddings of the source and destination names with a one-hot encoding of the requested relation. For ACT, MT-ACT, DP, DP3, and BAKU, a trainable adapter projects each token to 64 dimensions and concatenates the projections in task order, so each command occupies a distinct position in the concatenated vector. The adapter maps this vector to the 384-dimensional instruction embedding used by the policy. Relate2Act represents the same order by adding a learned embedding of each command's list position to its projected token before the relationship encoder's transformer attends jointly to commands and objects (Section~\ref{supp:encoder}). 3DDA receives the ordered sequence directly, with one language token per command.

On LIBERO and RoboCasa-Atomic, Relate2Act and all baselines receive the same Sentence-BERT embedding of the task instruction.

\paragraph{Action prediction and optimization.}
We use a batch size of 64 for the benchmark comparisons. Chunked policies execute the first eight predicted actions before observing the scene again. For policies trained to predict actions in a shared layout, channels that remain constant throughout the training data are excluded from the loss and restored to their recorded values at inference. Section~\ref{supp:published_observations} gives the separate comparisons in which baselines use their published observations, including the camera and execution settings for those runs.

\section{Long-Horizon Execution and Generalization}
\label{supp:additional_results}

\subsection{Main-Paper Tables with Standard Deviations}

Tables~\ref{tab:supp_command_counts}, \ref{tab:supp_generalization}, \ref{tab:supp_atomic}, and~\ref{tab:supp_libero} repeat the RoboCasa-Relations, generalization, RoboCasa-Atomic, and LIBERO results of main-paper Tables~1 and~2 with sample standard deviations over seeds. Table~\ref{tab:supp_command_counts} adds the breakdown by task length and the policy sizes, and Table~\ref{tab:supp_generalization} adds novel-command completion. Table~\ref{tab:supp_decoder_ablations} repeats main-paper Table~3 with standard deviations and parameter counts. Table~\ref{tab:supp_real} gives the per-task real-world results behind Fig.~4 and the real-world column of main-paper Table~1.

For the breakdown by task length, we group trained tasks by the number of subtasks requested at the start of each trial, so success on a three-subtask task requires completing all three commands in order. Relate2Act's 6.2M parameters in Table~\ref{tab:supp_command_counts} include both the frozen relationship encoder and the action decoder. For novel combinations, Table~\ref{tab:supp_generalization} also reports whether the policy reaches and completes the withheld command in order, so a trial can succeed on the novel combination and fail on a subsequent subtask.
\begin{table}[!htbp]
    \centering
    \caption{\textbf{Real-world task execution.} Full-task success (\%) over ten trials per task and 100 trials per method. Ours denotes Relate2Act. DP denotes Diffusion Policy. 3DDA denotes 3D Diffuser Actor. Best result per row is bold, including ties.}
    \label{tab:supp_real}
    \small
    \setlength{\tabcolsep}{2pt}
    \renewcommand{\arraystretch}{1.12}
    \begin{tabular*}{\linewidth}{@{\extracolsep{\fill}}lrrrrrr@{}}
\toprule
Task & ACT & DP & DP3 & MT-ACT & 3DDA & \textbf{Ours} \\
\midrule
\multicolumn{7}{@{}l}{\textit{1 subtask}} \\
Apple on plate & 40 & 50 & 60 & 90 & \textbf{100} & 90 \\
Cup on plate & 60 & 60 & 40 & 50 & 80 & \textbf{90} \\
Orange on plate & 50 & 10 & 10 & 80 & \textbf{100} & 90 \\
Peach in bowl & 50 & 60 & 30 & \textbf{100} & \textbf{100} & \textbf{100} \\
\addlinespace[2pt]
\multicolumn{7}{@{}l}{\textit{2 subtasks}} \\
Fruit in plate & 0 & 0 & 0 & 20 & \textbf{100} & 80 \\
Pack breakfast & 0 & 0 & 0 & 0 & \textbf{90} & \textbf{90} \\
Stack dishes & 0 & 0 & 0 & 0 & 60 & \textbf{80} \\
\addlinespace[2pt]
\multicolumn{7}{@{}l}{\textit{3 subtasks}} \\
Pack basket & 0 & 0 & 0 & 10 & 20 & \textbf{60} \\
Pack fruit & 0 & 0 & 0 & 10 & 40 & \textbf{60} \\
Set breakfast & 0 & 0 & 0 & 20 & 10 & \textbf{70} \\
\midrule
Overall & 20 & 18 & 14 & 38 & 70 & \textbf{81} \\
\bottomrule
    \end{tabular*}
\end{table}

\begin{table}[!htbp]
    \centering
    \caption{\textbf{RoboCasa-Relations results and model sizes.} Full-task success (\%) on 549 trained-task trials per seed. Overall entries report mean $\pm$ sample standard deviation. Task length is measured in subtasks, with trials pooled across seeds for each length; each seed has 270 one-subtask, 150 two-subtask, 119 three-subtask, and ten four-subtask trials. The single four-subtask task is not shown as a column: its pooled success is 6.7\% for Relate2Act and 3DDA and 0.0\% for the other methods with tracked points, and 36.0\% for Relate2Act, 2.0\% for 3DDA, and 0.0\% for the other methods with simulator points. All methods use 300k training updates. Best result within each input setting is bold, including ties.}
    \label{tab:supp_command_counts}
    \small
    \setlength{\tabcolsep}{2pt}
    \renewcommand{\arraystretch}{1.12}
    \begin{tabular*}{\linewidth}{@{\extracolsep{\fill}}llrrrr@{}}
\toprule
\multirow{2}{*}{Method} & \multirow{2}{*}{Params.} & \multirow{2}{*}{Overall} & \multicolumn{3}{c}{Subtasks} \\
\cmidrule(l){4-6}
 & & & 1 & 2 & 3 \\
\midrule
\multicolumn{6}{@{}l}{\textit{Tracked points (3 seeds)}} \\
ACT & 20.7M & $5.1 \pm 5.8$ & 10.0 & 0.7 & 0.0 \\
BAKU & 8.3M & $10.9 \pm 10.5$ & 20.2 & 3.3 & 0.0 \\
DP & 69.5M & $26.5 \pm 1.4$ & 44.3 & 17.3 & 0.0 \\
DP3 & 255.1M & $10.3 \pm 0.8$ & 16.8 & 6.9 & 0.6 \\
MT-ACT & 73.5M & $43.2 \pm 9.3$ & 64.4 & 38.9 & 4.2 \\
3DDA & 8.0M & $46.0 \pm 3.2$ & 65.1 & 44.7 & 7.6 \\
\textbf{Relate2Act} & 6.2M & $\mathbf{78.9} \pm 2.7$ & \textbf{95.7} & \textbf{80.2} & \textbf{45.1} \\
\midrule
\multicolumn{6}{@{}l}{\textit{Simulator points (5 seeds)}} \\
ACT & 20.7M & $10.7 \pm 2.5$ & 19.7 & 3.9 & 0.0 \\
BAKU & 8.3M & $13.5 \pm 7.8$ & 24.7 & 4.9 & 0.2 \\
DP & 69.5M & $28.9 \pm 1.8$ & 48.6 & 18.1 & 0.3 \\
DP3 & 255.1M & $16.7 \pm 3.0$ & 23.4 & 14.8 & 5.4 \\
MT-ACT & 73.5M & $54.7 \pm 7.0$ & 76.1 & 53.6 & 12.1 \\
3DDA & 8.0M & $42.0 \pm 2.8$ & 65.7 & 32.7 & 3.2 \\
\textbf{Relate2Act} & 6.2M & $\mathbf{88.2} \pm 1.5$ & \textbf{97.3} & \textbf{90.9} & \textbf{68.2} \\
\bottomrule
    \end{tabular*}
\end{table}

\begin{table}[!htbp]
    \centering
    \caption{\textbf{Generalization to held-out orders and novel object--relation combinations on RoboCasa-Relations.} Success (\%), mean $\pm$ sample standard deviation over the indicated seeds. Each seed has 406 held-out-order and 160 novel-combination trials. Novel-combination metrics distinguish full-task success from novel-command completion. Best simulator-point result per column is bold.}
    \label{tab:supp_generalization}
    \small
    \setlength{\tabcolsep}{2pt}
    \renewcommand{\arraystretch}{1.12}
    \begin{tabular*}{\linewidth}{@{\extracolsep{\fill}}lrrr@{}}
\toprule
 &  & \multicolumn{2}{c}{Novel combinations} \\
\cmidrule(lr){3-4}
Method & Held-out orders & Full task & Novel command \\
\midrule
\multicolumn{4}{@{}l}{\textit{Simulator points (5 seeds)}} \\
ACT & $0.2 \pm 0.1$ & $1.9 \pm 1.3$ & $2.4 \pm 0.9$ \\
BAKU & $0.0 \pm 0.1$ & $1.4 \pm 1.4$ & $1.8 \pm 1.9$ \\
DP & $0.3 \pm 0.3$ & $1.6 \pm 1.3$ & $3.6 \pm 1.4$ \\
DP3 & $0.1 \pm 0.1$ & $2.1 \pm 1.3$ & $3.5 \pm 1.6$ \\
MT-ACT & $1.9 \pm 0.4$ & $5.9 \pm 2.4$ & $13.1 \pm 1.8$ \\
3DDA & $1.2 \pm 0.6$ & $12.1 \pm 3.5$ & $22.1 \pm 4.1$ \\
\textbf{Relate2Act} & $\mathbf{41.7} \pm 3.3$ & $\mathbf{47.4} \pm 5.0$ & $\mathbf{60.1} \pm 4.0$ \\
\midrule
\multicolumn{4}{@{}l}{\textit{Tracked points (3 seeds)}} \\
Relate2Act & $29.4 \pm 1.7$ & $37.7 \pm 1.3$ & $50.2 \pm 2.2$ \\
\bottomrule
    \end{tabular*}
\end{table}

\subsection{Conditional Subtask Completion}
\label{supp:conditional_completion}

To identify where a sequence breaks down, we measure how often each policy completes the next subtask among the trials in which it completed every preceding subtask. Let $E_j$ denote completion of the first $j$ subtasks in order, with $E_0$ containing all trials. The conditional completion rate at position $j$ is $q_j=P(E_j\mid E_{j-1})$, and the probability of completing a task of length $K$ is $P(E_K)=\prod_{j=1}^{K}q_j$. Each policy's second-subtask rate therefore uses the trials in which that policy completed the first subtask. The main paper reports these rates for the nine two-subtask tasks of LIBERO-10, with 2,250 trials per method over five seeds, and for the three-subtask RoboCasa-Relations trained tasks with simulator points.

\begin{table}[!htbp]
    \centering
    \caption{\textbf{RoboCasa-Atomic results.} Success (\%) on 24 tasks, with 50 trials per task per seed. Mean $\pm$ sample standard deviation over three seeds. Tracked inputs use simulator fixtures. Best result per column is bold.}
    \label{tab:supp_atomic}
    \small
    \setlength{\tabcolsep}{4pt}
    \renewcommand{\arraystretch}{1.12}
    \begin{tabular*}{\linewidth}{@{\extracolsep{\fill}}lrr@{}}
\toprule
Method & Tracked points & Simulator points \\
\midrule
ACT & $27.9 \pm 1.7$ & $28.8 \pm 2.0$ \\
BAKU & $32.9 \pm 0.4$ & $31.6 \pm 1.5$ \\
MT-ACT & $34.3 \pm 1.7$ & $37.5 \pm 2.6$ \\
DP & $35.3 \pm 0.7$ & $35.5 \pm 0.6$ \\
DP3 & $42.6 \pm 1.0$ & $43.2 \pm 1.5$ \\
3DDA & $39.8 \pm 3.5$ & $48.4 \pm 4.5$ \\
\textbf{Relate2Act} & $\mathbf{49.2} \pm 1.5$ & $\mathbf{56.6} \pm 0.5$ \\
\bottomrule
    \end{tabular*}

\end{table}
\begin{table}[!htbp]
    \centering
    \caption{\textbf{LIBERO results.} Success (\%) over 500 episodes per suite per seed. Mean $\pm$ sample standard deviation across five seeds. Spatial denotes LIBERO-Spatial. Best result within each input setting is bold.}
    \label{tab:supp_libero}
    \small
    \setlength{\tabcolsep}{4pt}
    \renewcommand{\arraystretch}{1.12}
    \begin{tabular*}{\linewidth}{@{\extracolsep{\fill}}lrr@{}}
\toprule
Method & Spatial & LIBERO-10 \\
\midrule
\multicolumn{3}{@{}l}{\textit{Tracked points}} \\
ACT & $80.7 \pm 3.3$ & $58.2 \pm 7.4$ \\
BAKU & $73.3 \pm 5.2$ & $37.5 \pm 8.1$ \\
MT-ACT & $83.2 \pm 4.0$ & $54.1 \pm 3.3$ \\
DP & $81.1 \pm 1.3$ & $53.5 \pm 3.1$ \\
DP3 & $88.3 \pm 1.5$ & $68.2 \pm 1.9$ \\
3DDA & $53.4 \pm 10.8$ & $33.1 \pm 9.2$ \\
\textbf{Relate2Act} & $\mathbf{92.9} \pm 1.3$ & $\mathbf{85.1} \pm 1.5$ \\
\midrule
\multicolumn{3}{@{}l}{\textit{Simulator points}} \\
ACT & $95.6 \pm 2.2$ & $64.4 \pm 3.4$ \\
BAKU & $76.5 \pm 6.2$ & $49.2 \pm 4.5$ \\
MT-ACT & $87.6 \pm 4.0$ & $56.6 \pm 5.6$ \\
DP & $83.7 \pm 3.2$ & $62.9 \pm 3.4$ \\
DP3 & $96.4 \pm 1.5$ & $77.4 \pm 1.4$ \\
3DDA & $62.0 \pm 13.8$ & $41.0 \pm 4.5$ \\
\textbf{Relate2Act} & $\mathbf{96.8} \pm 0.8$ & $\mathbf{90.5} \pm 1.5$ \\
\bottomrule
    \end{tabular*}

\end{table}

\section{Baselines with Their Published Observations}
\label{supp:published_observations}

The shared-point comparisons evaluate how policies act on the same object geometry. Here we ask how the baselines perform when they receive the camera observations used in their published systems. Within each benchmark, we match the demonstrations, task instructions, training budget, and evaluation trials to the shared-point comparison. We also evaluate BAKU under its published training and execution protocol to check how closely our implementation reproduces its reported LIBERO-10 result.

\paragraph{Camera views and action execution on LIBERO-10.}
Adding a wrist camera gives the image policies a second view of the scene as the gripper approaches an object. With 60k training updates and eight actions executed per prediction, adding this view to the agent-view camera raises BAKU's full-task success from 57.3\% to 78.3\% (Table~\ref{tab:supp_native_libero}). VIOLA~\cite{zhu2022viola}, which extracts features from detected object regions, improves from 56.6\% with the agent view to 68.2\% with both views. Both policies receive $128\times128$ RGB images from each camera. Under the same training budget, Relate2Act achieves 85.1\% with tracked points and 90.5\% with simulator points.

BAKU's published setup also combines predictions across time. At every control step, the policy predicts a new action chunk and combines the actions that overlapping chunks predict for the current step. At the same 60k-update budget, this execution rule gives BAKU 61.4\% success with the agent view and 79.7\% with both views. When we also follow the published training recipe, using all 500 demonstrations and 600k updates, our two-camera BAKU implementation reaches 87.2\%, close to the authors' reported 86\%.

\paragraph{3D observations on RoboCasa-Relations.}
Both 3DDA and DP3 complete more trained tasks when they receive the shared object points. With its published visual encoder, 3DDA extracts CLIP features from a $192\times256$ front-camera image and uses depth to locate those features in 3D. 3DDA reaches 23.3 $\pm$ 8.3\% success (mean $\pm$ sample standard deviation) with this RGB-D input across three seeds. With shared object points, 3DDA reaches 46.0\% with tracked points and 42.0\% with simulator points. We use inverse kinematics to convert its predicted gripper poses into joint targets for the benchmark controller. DP3 receives a cloud of 1,024 points obtained by cropping the front camera's depth observations to the robot workspace. DP3 reaches 7.7 $\pm$ 0.9\% with this cloud across three seeds. With shared object points, DP3 reaches 10.3\% with tracked points and 16.7\% with simulator points. Relate2Act completes 78.9\% of trained tasks with tracked points and 88.2\% with simulator points (Table~\ref{tab:supp_command_counts}).

\paragraph{VIOLA with shared object points.}
To compare two policies that represent objects individually, we also train VIOLA with the same object points as Relate2Act, replacing each image region's visual features with a PointNet encoding of that object's points. VIOLA predicts actions from the resulting object features, while Relate2Act selects the source and destination for the active command and conditions its decoder on their geometry.

With tracked points, VIOLA achieves 80.2\% on LIBERO-Spatial and 56.0\% on LIBERO-10, compared with 92.9\% and 85.1\% for Relate2Act. With simulator points, VIOLA reaches 91.7\% and Relate2Act reaches 96.8\% on LIBERO-Spatial. On LIBERO-10, VIOLA reaches 65.4\% and Relate2Act reaches 90.5\%. On RoboCasa-Relations, VIOLA completes 16.0 $\pm$ 14.1\% of trained tasks across three seeds with tracked points and 18.8 $\pm$ 7.2\% across five seeds with simulator points. With simulator points, VIOLA completes 0.0\% of tasks with held-out command orders and 2.1\% of tasks containing a novel combination, compared with 41.7\% and 47.4\% for Relate2Act.

\begin{table}[!htbp]
    \centering
    \caption{\textbf{Baselines with their published observations on LIBERO-10.} Success (\%), mean $\pm$ sample standard deviation over five seeds and 500 episodes per seed. Image rows use $128\times128$ renders of the agent-view camera and, where indicated, the wrist camera. The matched-budget rows use 60k updates, batch size 64, and the corresponding prepared demonstrations. $\ast$ BAKU's published recipe uses all 500 demonstrations, 600k updates, and temporal aggregation.}
    \label{tab:supp_native_libero}
    \small
    \setlength{\tabcolsep}{4pt}
    \renewcommand{\arraystretch}{1.10}
    \begin{tabular*}{\linewidth}{@{\extracolsep{\fill}}llr@{}}
\toprule
Method & Observation & LIBERO-10 \\
\midrule
\multirow{5}{*}{BAKU} & Tracked points & $37.5 \pm 8.1$ \\
 & Simulator points & $49.2 \pm 4.5$ \\
 & Agent-view RGB & $57.3 \pm 3.9$ \\
 & Agent-view + wrist RGB & $78.3 \pm 3.9$ \\
 & Agent-view + wrist RGB$^\ast$ & $87.2 \pm 1.1$ \\
\midrule
\multirow{4}{*}{VIOLA} & Tracked points & $56.0 \pm 1.9$ \\
 & Simulator points & $65.4 \pm 1.5$ \\
 & Agent-view RGB + proposals & $56.6 \pm 0.7$ \\
 & Agent-view + wrist RGB + proposals & $68.2 \pm 1.9$ \\
\midrule
\multirow{2}{*}{\textbf{Relate2Act}} & Tracked points & $\mathbf{85.1} \pm 1.5$ \\
 & Simulator points & $\mathbf{90.5} \pm 1.5$ \\
\bottomrule
    \end{tabular*}
\end{table}

\begin{table}[!htbp]
    \centering
    \caption{\textbf{Representation ablations on RoboCasa-Relations with simulator points.} Success (\%), mean $\pm$ sample standard deviation across five seeds. Trained tasks, held-out orders, and novel combinations report full-task success. Novel command reports completion of the withheld source--relation--destination command. Best result per row is bold.}
    \label{tab:supp_ablations}
    \small
    \setlength{\tabcolsep}{2pt}
    \renewcommand{\arraystretch}{1.12}
    \begin{tabular*}{\linewidth}{@{\extracolsep{\fill}}lrrr@{}}
\toprule
Metric & \shortstack{Sentence\\input} & \shortstack{No predicate\\head} & Relate2Act \\
\midrule
Trained tasks & $86.8 \pm 1.6$ & $\mathbf{88.4} \pm 1.2$ & $88.2 \pm 1.5$ \\
Held-out orders & $2.1 \pm 0.9$ & $22.4 \pm 5.6$ & $\mathbf{41.7} \pm 3.3$ \\
Novel combinations & $9.8 \pm 3.1$ & $34.0 \pm 4.3$ & $\mathbf{47.4} \pm 5.0$ \\
Novel command & $19.5 \pm 3.2$ & $48.9 \pm 5.0$ & $\mathbf{60.1} \pm 4.0$ \\
\bottomrule
    \end{tabular*}
\end{table}

\begin{table*}[t]
    \centering
    \caption{\textbf{Matched-seed decoder and training ablations.} Success (\%), mean $\pm$ sample standard deviation over five seeds with simulator points. Trained tasks, held-out orders, and novel combinations report full-task success. Novel command reports completion of the withheld command. The corresponding denominators are 549, 406, 160, and 160 trials per seed. Parameter counts include the relationship encoder where the variant uses it.}
    \label{tab:supp_decoder_ablations}
    \small
    \setlength{\tabcolsep}{4pt}
    \renewcommand{\arraystretch}{1.10}
    \begin{tabular*}{\linewidth}{@{\extracolsep{\fill}}lrrrrr@{}}
\toprule
Variant & Params. & Trained tasks & Held-out orders & Novel combinations & Novel command \\
\midrule
ACT baseline & 20.7M & $10.7 \pm 2.5$ & $0.2 \pm 0.1$ & $1.9 \pm 1.3$ & $2.4 \pm 0.9$ \\
ACT decoder & 21.4M & $66.0 \pm 3.2$ & $13.7 \pm 5.1$ & $27.9 \pm 4.0$ & $45.0 \pm 3.9$ \\
Relate2Act & 6.2M & $88.2 \pm 1.5$ & $41.7 \pm 3.3$ & $47.4 \pm 5.0$ & $60.1 \pm 4.0$ \\
Soft selection & 6.2M & $89.1 \pm 1.0$ & $43.0 \pm 4.0$ & $45.9 \pm 3.7$ & $59.4 \pm 4.2$ \\
Joint training & 6.2M & $90.3 \pm 1.1$ & $38.6 \pm 4.8$ & $39.5 \pm 3.7$ & $54.4 \pm 3.3$ \\
Concatenation & 6.9M & $89.5 \pm 1.3$ & $42.6 \pm 2.1$ & $45.4 \pm 4.3$ & $59.6 \pm 5.8$ \\
All objects + flags & 6.2M & $81.1 \pm 1.8$ & $27.0 \pm 3.0$ & $34.6 \pm 3.7$ & $51.6 \pm 6.2$ \\
No relation word & 6.2M & $82.0 \pm 1.0$ & $35.8 \pm 1.7$ & $21.0 \pm 2.4$ & $31.6 \pm 2.5$ \\
\bottomrule
    \end{tabular*}
\end{table*}

\section{What the Relationship State Contributes}

\subsection{Relation and Command Information}

To carry out familiar commands in a new order, the policy must determine which command is active from the requested sequence and the current scene. We test the contribution of each signal on RoboCasa-Relations with simulator points (Table~\ref{tab:supp_ablations}). When we replace the individual command tokens with a single sentence embedding, the policy still completes 86.8\% of trained tasks, yet it completes only 2.1\% of tasks with held-out orders, compared with 41.7\% for Relate2Act. Keeping the command tokens and removing the predicate head, which predicts whether each requested relation holds in the scene, gives 88.4\% success on trained tasks and 22.4\% on held-out orders. Both the command sequence and evidence of which relations already hold help the encoder follow a new order.

Once the encoder selects the source and destination, their geometry tells the decoder where the objects are. The requested relation tells it how to place one relative to the other. To test the contribution of that instruction, we remove the relation from the decoder input while retaining the selected objects' geometry and the robot-state history (Table~\ref{tab:supp_decoder_ablations}). The largest drop occurs on tasks containing a withheld source--relation--destination combination. Relate2Act completes the withheld command in 60.1\% of trials and the full task in 47.4\%. Without the relation, the decoder completes the withheld command in 31.6\% of trials and the full task in 21.0\%.

\begin{table}[!htbp]
    \centering
    \caption{\textbf{Grounding accuracy during closed-loop execution.} Per-replan accuracy (\%), reweighted to each split's full evaluation success rate, from 135 re-run trials per point source. Command denotes the active-command index. All three requires the command, source, and destination to be correct together.}
    \label{tab:supp_grounding}
    \small
    \setlength{\tabcolsep}{2pt}
    \renewcommand{\arraystretch}{1.10}
    \begin{tabular*}{\linewidth}{@{\extracolsep{\fill}}lrrrr@{}}
\toprule
Split & Command & Source & Dest. & All three \\
\midrule
\multicolumn{5}{@{}l}{\textit{Simulator points}} \\
Trained tasks & 94.4 & 95.0 & 99.7 & 93.1 \\
Held-out orders & 67.8 & 65.2 & 99.6 & 64.9 \\
Novel combinations & 79.4 & 77.1 & 100.0 & 71.7 \\
\midrule
\multicolumn{5}{@{}l}{\textit{Tracked points}} \\
Trained tasks & 92.0 & 90.8 & 97.2 & 89.4 \\
Held-out orders & 65.2 & 56.9 & 97.6 & 56.6 \\
Novel combinations & 80.8 & 75.4 & 99.8 & 72.6 \\
\bottomrule
    \end{tabular*}
\end{table}

\begin{table*}[t]
    \centering
    \caption{\textbf{Policy-training budgets.} Full-task success (\%), mean $\pm$ sample standard deviation across three seeds using simulator points. Encoder pretraining is excluded from policy-update counts.}
    \label{tab:supp_policy_budget}
    \small
    \setlength{\tabcolsep}{4pt}
    \renewcommand{\arraystretch}{1.10}
    \begin{tabular*}{\linewidth}{@{\extracolsep{\fill}}lrrrrrr@{}}
\toprule
Method & 50k & 100k & 150k & 200k & 250k & 300k \\
\midrule
Relate2Act & $74.0 \pm 1.2$ & $82.5 \pm 0.2$ & $83.8 \pm 1.0$ & $86.3 \pm 0.8$ & $87.6 \pm 2.3$ & $87.4 \pm 1.3$ \\
MT-ACT & $11.3 \pm 6.4$ & $27.6 \pm 11.3$ & $38.7 \pm 6.5$ & $49.5 \pm 3.2$ & $49.4 \pm 5.0$ & $59.1 \pm 2.9$ \\
DP & $4.8 \pm 1.0$ & $12.1 \pm 1.5$ & $16.8 \pm 1.7$ & $22.5 \pm 0.4$ & $25.3 \pm 2.8$ & $28.5 \pm 0.5$ \\
DP3 & $7.1 \pm 0.7$ & $9.5 \pm 0.7$ & $11.7 \pm 1.6$ & $14.0 \pm 0.6$ & $15.3 \pm 0.8$ & $16.9 \pm 2.7$ \\
ACT & $1.9 \pm 1.3$ & $2.1 \pm 1.1$ & $4.3 \pm 1.6$ & $7.0 \pm 1.5$ & $9.0 \pm 3.0$ & $11.4 \pm 3.0$ \\
BAKU & $1.2 \pm 0.9$ & $4.7 \pm 2.1$ & $7.2 \pm 4.0$ & $7.8 \pm 6.3$ & $13.3 \pm 4.7$ & $8.7 \pm 1.4$ \\
3DDA & $2.0 \pm 1.4$ & $15.3 \pm 8.5$ & $24.4 \pm 1.6$ & $30.2 \pm 7.5$ & $37.8 \pm 3.2$ & $40.1 \pm 1.4$ \\
\bottomrule
    \end{tabular*}
\end{table*}

\begin{table}[!htbp]
    \centering
    \caption{\textbf{Where additional policy updates improve execution.} Full-task success (\%), mean $\pm$ sample standard deviation across three seeds with simulator points, grouped by task length. Each seed includes 270 one-subtask, 150 two-subtask, and 119 three-subtask trials; the ten four-subtask trials per seed are not shown.}
    \label{tab:supp_budget_task_length}
    \small
    \setlength{\tabcolsep}{2pt}
    \renewcommand{\arraystretch}{1.10}
    \begin{tabular*}{\linewidth}{@{\extracolsep{\fill}}lrrr@{}}
\toprule
Method (updates) & 1 subtask & 2 subtasks & 3 subtasks \\
\midrule
Relate2Act (50k) & $93.8 \pm 1.3$ & $71.3 \pm 2.4$ & $38.4 \pm 1.9$ \\
Relate2Act (300k) & $97.0 \pm 0.6$ & $88.7 \pm 2.7$ & $69.5 \pm 1.3$ \\
MT-ACT (50k) & $21.4 \pm 11.9$ & $2.9 \pm 2.0$ & 0.0 \\
MT-ACT (300k) & $80.2 \pm 3.9$ & $59.8 \pm 10.0$ & $15.1 \pm 3.9$ \\
\bottomrule
    \end{tabular*}
\end{table}

\subsection{Decoder and Training Ablations}
\label{supp:decoder_ablations}

\paragraph{Which objects reach the decoder.}
We compare ways of constructing and using the decoder input on the same demonstrations, with simulator points and five matched training seeds (Table~\ref{tab:supp_decoder_ablations}). To test whether identifying the object roles is sufficient, we give the decoder the centroid and extent of every object, flag the source and destination, and pool the object features into a conditioning vector of the same width as Relate2Act's. On held-out orders, this policy completes 27.0\% of tasks and Relate2Act completes 41.7\%. The conditional completion rates in the main paper, defined in Section~\ref{supp:conditional_completion}, show where the difference emerges on trained three-subtask tasks, with the largest gains from selecting the pair after the first subtask.

\paragraph{How the decoder uses the selected objects.}
Soft selection uses the encoder's source probabilities to compute a weighted average of object geometry for the source and independently uses its destination probabilities to do the same for the destination. With the encoder frozen, soft selection and choosing the most likely object for each role give similar results across splits. Changing how the conditioning vector enters the diffusion decoder also has little effect on success. Concatenating it with the inputs to each U-Net block in place of FiLM increases the policy from 6.18M to 6.87M parameters, including the frozen encoder, and increases the trainable parameters from 5.02M to 5.71M.

\paragraph{Whether to update the encoder during decoder training.}
We use soft selection in both variants so that the comparison isolates the effect of updating the encoder. In joint training, the action loss and the classification losses for the active command, source, and destination update the network together, using learning rates of $3\times10^{-4}$ for the encoder and $10^{-4}$ for the decoder. All 6.18M parameters are trainable. On trained tasks, joint training reaches 90.3\% and frozen soft selection reaches 89.1\%. On novel combinations, joint training completes 39.5\% of full tasks and frozen soft selection completes 45.9\%.

\paragraph{Transferring the relationship state to ACT.}
To test whether another action model can use the same relationship state, we give ACT a single 128-dimensional conditioning token constructed from the selected pair's geometry, the robot-state history, and the requested relation, as in our diffusion decoder. We retain ACT's action model, reconstruction and KL losses, and optimizer. With this input, ACT completes 66.0\% of trained tasks and 27.9\% of novel-combination tasks, compared with 10.7\% and 1.9\% for the ACT baseline. The choice of decoder matters more as task length increases. With relationship conditioning, the diffusion and ACT decoders complete 97.3\% and 91.0\% of single-subtask tasks, respectively. The diffusion decoder completes 90.9\% of two-subtask tasks and 68.2\% of three-subtask tasks, compared with 55.7\% and 27.9\% for the relationship-conditioned ACT decoder.

\subsection{Grounding Accuracy and Failure Attribution}
\label{supp:grounding_analysis}

To measure how reliably the encoder identifies the active command and its objects as the robot acts, we rerun 135 trials with tracked points and 135 with simulator points. For each point source and evaluation split, the trials were sampled from the stored evaluations with a fixed seed, with failed trials over-represented. At each replan, we check the command, source, and destination predictions individually and record whether all three are correct (Table~\ref{tab:supp_grounding}). Within each evaluation split, we weight replans from successful and failed trials to reflect the proportion of each outcome in the full evaluation. On held-out demonstration frames, the encoder identifies the source and destination with 99--100\% accuracy.

The failure attribution covers the failed trials whose outcome reproduced when rerun. The main paper reports the attribution with tracked points; with simulator points, a grounding error precedes failure in 83\%, 85\%, and 72\% of these trials on trained tasks, held-out orders, and novel combinations. The first error is most often in identifying the active command: the encoder advances before the current subtask is complete or continues to select a command the robot has already completed. Because the active command guides source selection, an error in command progress can lead the policy to reach for the wrong object.

\section{Training Data and Policy Updates}

\subsection{Demonstration Efficiency}
\label{supp:data_efficiency}

The full RoboCasa-Relations training set contains 3,350 demonstrations across the base tasks and their variants (Section~\ref{supp:robocasa_relations}). To measure how success depends on the amount of training data, we form two smaller training sets by selecting approximately one quarter or one half of each task's demonstrations. Summed across tasks, these subsets contain 812 and 1,665 demonstrations, respectively. At each of the three dataset sizes, Relate2Act and MT-ACT train on the same demonstrations for 300k policy updates. We retrain the relationship encoder on each subset so that every learned component of Relate2Act sees only the demonstrations available at that budget. We evaluate full-task success on trained tasks with simulator points and report the mean and sample standard deviation across three seeds.

With one quarter, one half, and all of the demonstrations, Relate2Act reaches $85.9\pm1.9$\%, $89.1\pm1.7$\%, and $87.4\pm1.3$\%, and MT-ACT reaches $47.8\pm6.1$\%, $57.5\pm5.9$\%, and $59.1\pm2.9$\%.

\subsection{Policy Updates and Task Length}
\label{supp:policy_budgets}

We next keep the full demonstration set fixed and vary the number of policy updates from 50k to 300k. Relate2Act's relationship encoder is a separate 1.2M-parameter network that we train once for 100 epochs and then keep frozen across all decoder budgets. The reported update counts for Relate2Act refer to the action decoder. After 50k updates, Relate2Act completes 74.0\% of trained tasks with simulator points, compared with 59.1\% for MT-ACT after 300k updates. Table~\ref{tab:supp_policy_budget} reports mean success and sample standard deviation across three seeds at each budget.

Additional updates yield the largest gains on tasks that require Relate2Act to complete several subtasks in sequence (Table~\ref{tab:supp_budget_task_length}). On single-subtask tasks, success is already 93.8\% at 50k updates and reaches 97.0\% at 300k, a gain of 3.2 percentage points. Over the same budgets, two-subtask success rises from 71.3\% to 88.7\%, and three-subtask success rises from 38.4\% to 69.5\%, a gain of 31.1 points on the longest tasks shown.

\end{document}